%% file: main.tex
\documentclass[sigconf]{acmart}

\AtBeginDocument{%
  }

\setcopyright{acmlicensed}
\copyrightyear{2027}
\acmYear{2027}
\setcopyright{cc}
\setcctype{by}
\acmConference[KDD '27]{Proceedings of the 33rd ACM SIGKDD Conference on Knowledge Discovery and Data Mining V.1}{August 01--05, 2027}{San Jose, CA, USA}
\acmBooktitle{Proceedings of the 33rd ACM SIGKDD Conference on Knowledge Discovery and Data Mining V.1 (KDD '27), August 01--05, 2027, San Jose, CA, USA}
\acmDOI{10.1145/3862868.3871115}
\acmISBN{979-8-4007-3134-1/2027/08}

\usepackage{algorithm}
\usepackage{algorithmic}

\usepackage[flushleft]{threeparttable}
\usepackage{multirow}

\usepackage{subfigure,amssymb,epsfig,verbatim,epstopdf}

\usepackage{booktabs}
\usepackage{makecell}
\usepackage{array}
\usepackage{graphicx}
\usepackage{subcaption}
\usepackage{xcolor}
\usepackage{amsmath}
\usepackage{siunitx}

\newcommand{\figorbox}[2][\linewidth]{%
  \IfFileExists{#2}
    {\includegraphics[width=#1]{#2}}
    {\fbox{%
      \parbox[c][2.6cm][c]{0.92\linewidth}{%
        \centering\small\texttt{#2}}}}
}

\begin{document}

\title{ACRL: Structured Multi-Context Reinforcement Learning for Complex Coverage Path Planning}

\author{Jingwen Li}
\affiliation{%
  \institution{Sichuan Normal University}
  \city{Chengdu}
  \country{China}
}
\email{lijingwen@sicnu.edu.cn}

\author{Yizhou Liu}
\affiliation{%
  \institution{Sichuan Normal University}
  \city{Chengdu}
  \country{China}
}
\email{20231302008@stu.sicnu.edu.cn}

\author{Yining Ma}
\authornote{Corresponding author.}
\affiliation{%
  \institution{Massachusetts Institute of Technology}
  \city{Cambridge}
   \state{MA}
  \country{USA}
}
\email{yiningma@mit.edu}

\author{Jianan Zhou}
\affiliation{%
  \institution{Nanyang Technological University}
  \city{Singapore}
  \country{Singapore}
}
\email{jianan004@e.ntu.edu.sg}

\author{Qinmin Zheng}
\affiliation{%
  \institution{watabot}
  \city{Cambridge}
   \state{MA}
  \country{USA}
}
\email{zhengqm@mit.edu}

\author{Zhiguang Cao}
\affiliation{%
  \institution{Singapore Management University}
  \city{Singapore}
  \country{Singapore}
}
\email{zhiguangcao@outlook.com}

\begin{abstract}

{\looseness=-1
Reinforcement learning (RL) has shown promise for Coverage Path Planning (CPP), yet existing methods often rely on manually designed or unstructured task distributions, limiting efficient learning under structured, multi-dimensional task variation. This challenge is central to real-world CPP, where irregular workspace geometry and dynamic environmental influences jointly affect task difficulty and effective coverage behavior. 
We study Complex Coverage Path Planning (CCPP) as a structured task family and formulate it as a Contextual Markov Decision Process (CMDP). We introduce Topological Branching Complexity (TBC) and Spatiotemporal Heterogeneity Complexity (SHC) to organize geometry- and  dynamics-induced variation into a two-dimensional context space. Based on this space, we propose Adaptive Curriculum Reinforcement Learning (ACRL), a structured multi-context RL framework that trains a unified policy via validation-gated curriculum progression. ACRL combines coverage- and environment-aware representations with Cluster-Routed Action Experts (CRAE) for adaptive behavior across contexts. 
Experiments show that ACRL outperforms strong heuristic and RL baselines across complexity regions. Further analyses reveal adaptive coverage behaviors across the context space. Our study suggests that task factors shaping learning difficulty and effective solution strategies can provide inductive biases for RL over complex tasks, guiding both curriculum design and policy adaptation.
\par}

\end{abstract}

\ccsdesc[500]{Computing methodologies~Knowledge representation and reasoning; Reinforcement learning}

\ccsdesc[500]{Mathematics of computing~Continuous optimization}

\keywords{Coverage Path Planning; Contextual Reinforcement Learning; Adaptive Curriculum Learning}

\renewcommand{\shortauthors}{Jingwen Li et al.}
\maketitle

\begingroup
\small
\noindent\raggedright
\textbf{Resource Availability:}
The source code of this paper has been made publicly available at \url{https://doi.org/10.5281/zenodo.25336022}.
\endgroup

\section{Introduction}
\label{sec:intro}
\input{Sections/Introduction}

\section{Related work}
\label{sec:relatedwork}
\input{Sections/Related_work}

\section{Problem Formulation}
\label{sec:formulation}

\input{Sections/Problem_Formulation}

\section{Methodology}
\label{sec:model}
\input{Sections/Methodology}

\section{Experiments}
\label{sec:exp}

\input{Sections/Experiments}

\vspace{1.7mm}
\section{Conclusions and future work}
\label{sec:conclusion}
This work studies CCPP as a structured multi-context RL problem, where geometry and environmental dynamics induce heterogeneous task variation and may favor different coverage solutions. We formulate CCPP as a CMDP and use TBC and SHC to organize the variation into a two-dimensional context space. ACRL combines validation-gated curriculum progression with context-aware policy adaptation through PAR, EAFE, and CRAE. Experiments demonstrate improved learning efficiency, robust performance over strong baselines, and adaptive coverage behaviors across diverse contexts.

Our findings motivate a broader design perspective in which task-family structure informs both curriculum organization and policy adaptation (Appendix~\ref{sec:broader_applicability}). Future work will explore data-driven discovery of task factors, curricula in higher-dimensional or evolving task spaces, extensions to multi-agent coverage and other structured decision-making problems, and generalization and convergence under non-stationary task distributions.



\begin{acks}
This work was supported by the National Natural Science Foundation of China (62306201) and the Natural Science Foundation of Sichuan Province, China (2025ZNSFSC1466).
\end{acks}

\bibliographystyle{ACM-Reference-Format}
\bibliography{main}

\appendix
\input{Sections/Appendix}

\end{document}

%% file: Sections/Introduction.tex
Coverage Path Planning (CPP) is a class of NP-hard combinatorial optimization problems \cite{arkin2000approximation} arising in a wide range of real-world applications, including automatic harvesting \cite{galceran2013survey}, maritime exploration \cite{ai2021coverage}, and visual inspection \cite{mansouri2018cooperative}. Given a target workspace, CPP seeks a trajectory that achieves the required coverage while minimizing operational costs such as travel distance, energy consumption, or mission risk. Classical heuristic planners~\cite{lee2011smooth} provide efficient and interpretable solutions by combining geometric decomposition with predefined motion patterns. While effective in many settings, such methods are typically most effective under regularized geometry and static, spatially homogeneous conditions. 
Real-world CPP may instead involve irregular geometries and spatiotemporally varying environmental influences (e.g., spatially varying winds or ocean currents). 
We refer to this broader task family as \emph{Complex Coverage Path Planning} (CCPP), where geometry and dynamics jointly induce structured, multi-dimensional variation in planning conditions (Figure~\ref{fig:ccpp}).

{\looseness=-1
Reinforcement learning (RL) offers a promising alternative by learning coverage policies directly from interaction \cite{carvalho2023reinforcement,jonnarthlearning2025,ye2022multi}. 
However, existing RL-based methods commonly train on designed instances or randomized environments without explicitly structuring task variation. This creates two challenges in CCPP. 
First, geometry and environmental dynamics interact to produce contexts that differ substantially in learning difficulty, making direct training over a flat mixture of contexts inefficient and unstable. 
Second, structured task variation may alter the relative effectiveness of coverage behaviors. 
As shown in Table~\ref{tab:behavior_motivation} and Figure~\ref{fig:behavior_pattern} (see more examples in Figure~\ref{fig:solver-trajectories}), existing solvers exhibit characteristic dominant patterns and relative cost profiles across context regions. Classical heuristics encode coverage behavior through prescribed motion rules, whereas
RL-based methods learn it implicitly within a shared policy. Although behavior alone does not determine performance, these observations indicate that fixed motion rules and monolithic behavior learning may both be inadequate under structured task variation. This raises a practical research question: \emph{Can we efficiently train a unified coverage policy over structured, multi-dimensional task variation while achieving robust performance and adaptive behavior across contexts?}
\par}


\newcommand{\SW}{\textsc{Sw}} 
\newcommand{\WP}{\textsc{Wp}} 
\newcommand{\BD}{\textsc{Bd}} 
\newcommand{\MX}{\textsc{Mx}} 
\newcommand{\TR}{\textsc{Tr}} 


{\looseness=-1
To address these challenges, we formalize CCPP as a Contextual Markov Decision Process (CMDP), where \emph{context} explicitly captures variations in workspace \emph{geometry} and spatiotemporally heterogeneous \emph{environmental dynamics}. 
We introduce two interpretable complexity measures to organize these variations. 
\emph{Topological Branching Complexity} (TBC) characterizes geometry-induced complexity via the branching, elongation, and narrowness of the workspace structure, whereas \emph{Spatiotemporal Heterogeneity Complexity} (SHC) captures
intensity-weighted spatial heterogeneity in environmental
dynamics over time. 
Together, TBC and SHC define a two-dimensional context space preserving the distinct yet interacting sources of CCPP variation. This explicit structure moves beyond fixed or implicitly mixed task distributions and provides an interpretable context family over which learning progress and policy behavior can be systematically studied.
\par}

\begin{table}[t]
\centering
\caption{Coverage behaviors and mean traversal costs for reaching
90\% coverage under representative task conditions.}
\label{tab:behavior_motivation}
\scriptsize
\begin{tabular}{lcccc}
\toprule
Method
& Type
& \makecell{Low complexity}
& \makecell{Geometry dominant}
& \makecell{Dynamics dominant} \\
\midrule
BCD
& Heuristic
& \makecell{\SW / 433}
& \makecell{\SW / 1185}
& \makecell{\SW / 2109} \\

BCD-A
& Heuristic
& \makecell{\SW / 403}
& \makecell{\SW / 1126}
& \makecell{\SW / 1995} \\

TSP
& Heuristic
& \makecell{\WP / 994}
& \makecell{\WP / 2394}
& \makecell{\WP / 4163} \\

RL-CPP
& RL
& \makecell{\SW / 406}
& \makecell{\SW / 1012}
& \makecell{\SW / 1835} \\

ACRL
& RL
& \makecell{\MX / 345}
& \makecell{\MX / 910}
& \makecell{\MX / 1615} \\
\bottomrule
\end{tabular}
\begin{tablenotes}
\item \textbf{Pattern modes:}
\SW: sweep-like;
\WP: waypoint/grid-like;
\MX: mixed.
Each cell reports dominant behavior/mean cost averaged over repeated runs on five instances per region; lower is better.
\end{tablenotes}
\end{table}

{\looseness=-1
Based on this space, we propose \emph{Adaptive Curriculum Reinforcement Learning} (ACRL), a \emph{structured multi-context RL framework} that trains a unified policy via validation-gated curriculum progression. The curriculum uses validation feedback to adapt the timing
of progression toward more complex regions, helping stabilize
learning across heterogeneous contexts. 
To remain aware of coverage evolution and responsive to environmental dynamics as the context distribution diversifies, 
ACRL integrates a \emph{Path-Aware Representation} (PAR), which distinguishes hard geometric constraints from soft, path-dependent coverage signals, with \emph{Environment-Aware Feature Extraction} (EAFE), which conditions decision features on heterogeneous dynamics. On top of the fused representation, ACRL further introduces \emph{Cluster-Routed Action Experts} (CRAE), a cluster-routed mixture-of-experts module that promotes behavioral flexibility under structured task variation.
Extensive experiments show that ACRL consistently outstrips strong heuristic and RL baselines across diverse contexts. Further behavior analyses reveal adaptive shifts in learned coverage patterns across the context space. 
\par}

Our contributions are summarized as follows: 
1) \emph{Conceptually}, we study efficient RL for CPP under structured, multi-dimensional task variation, and formulate CCPP as a CMDP over an interpretable two-dimensional context space. 
2) \emph{Methodologically}, we propose ACRL, a structured multi-context RL framework that trains a unified policy through validation-gated curriculum progression. ACRL further combines coverage- and
environment-aware representations with CRAE for behavior adaptation across contexts. 
3) \emph{Experimentally}, extensive evaluations show that ACRL consistently outperforms strong heuristic and RL baselines, while ablations and behavior analyses validate the proposed learning framework and behavioral flexibility across contexts. 
These contributions highlight a broader perspective on RL for complex optimization problems: task factors shaping learning difficulty and solution structure can provide inductive biases for curriculum organization and policy design.

%% file: Sections/Related_work.tex
\begin{figure}
  \includegraphics[width=0.48\textwidth]{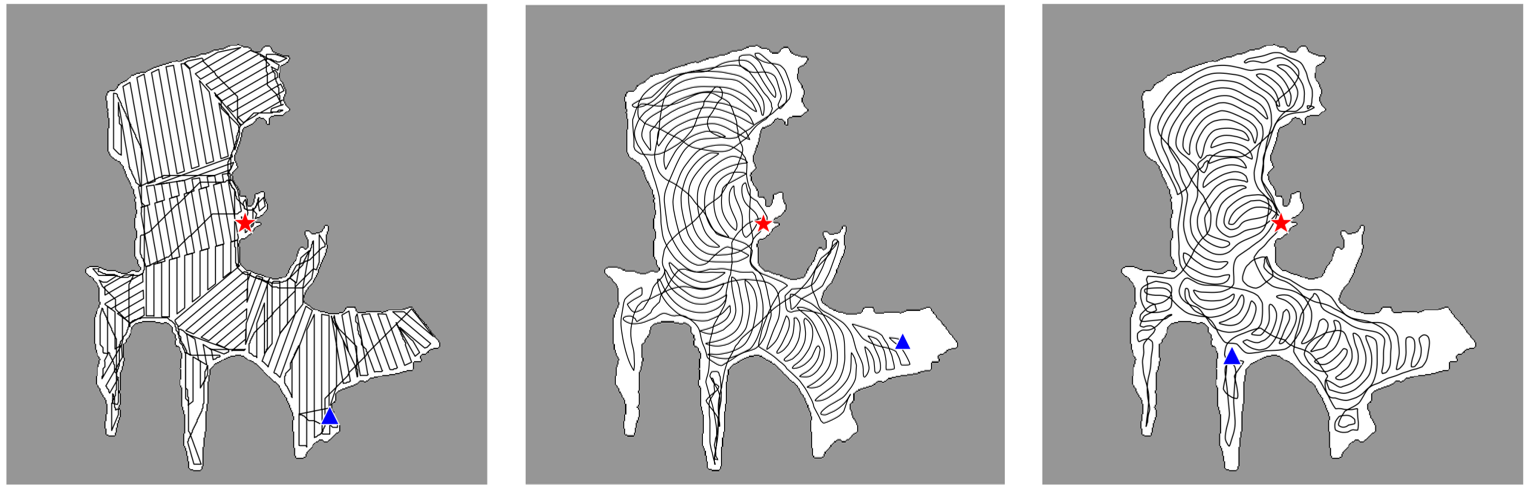}
  \caption{Coverage patterns on a geometry-dominant instance: BCD-A (1168), RL-CPP-A (1123), and ACRL (1082). 
}
  \label{fig:behavior_pattern}
  \vspace{-12pt}
\end{figure}
\noindent\textbf{Classical CPP Methods.} Classical CPP planners mainly follow cellular decomposition, grid-based traversal, or frontier-based exploration. 
Decomposition methods partition the workspace into cells and apply predefined coverage patterns \cite{acar2002morse,choset1998coverage}. Grid-based methods construct coverage paths on discretized workspaces \cite{yang2004neural}, with extensions for obstacle handling and weighted traversal \cite{palacios2017optimal,carlson2023optimal}. Frontier-based methods iteratively select boundaries between covered and uncovered regions, considering region priority \cite{datta2021prioritized}, uncertainty \cite{liu2022estimated}, and improved frontier selection \cite{colares2016next}. 
These methods are efficient and interpretable, but their typical discretized representations and handcrafted motion primitives limit adaptation to complex settings with irregular geometry and heterogeneous environmental dynamics.

\noindent\textbf{RL-based CPP Methods.} 
RL-based CPP methods can be broadly divided into hybrid or end-to-end manners. Hybrid approaches preserve classical planning structures while learning selected decisions, such as cell visiting orders \cite{chen2019adaptive} or frontier-based exploration \cite{niroui2019deep}. Such methods are still limited in geometric priors. 
End-to-end methods directly map observations to navigation actions. Representative studies include improving zero-shot size generalization through size-agnostic representations and environment randomization \cite{carvalho2025deep}, or learn online coverage policies in unknown environments from manually designed layouts \cite{jonnarthlearning2025}. However, existing methods typically train on fixed or implicitly mixed distributions without exploiting the structure of task variation, which can reduce learning efficiency under structured, multi-dimensional task variation.

\noindent\textbf{Curriculum Learning and Contextual Reinforcement Learning.} 
Curriculum learning improves learning efficiency and stability by ordering training tasks from easier to harder tasks \cite{bengio2009curriculum, wang2021survey}. 
Early curricula commonly use manually designed schedules over problem size, goal distance or related difficulty proxies \cite{zhou2023towards, li2025enhancing, jonnarthlearning2025}. Subsequent studies develop adaptive curricula that adjust task sampling online based on learning feedback, including goal-conditioned learning \cite{liu2022learn,gong2024goal}, reverse curriculum generation \cite{florensa2017reverse}, and teacher-student task sampling \cite{matiisen2019teacher}. Contextual RL instead models related tasks as a family of MDPs indexed by context variables \cite{hallak2015contextual}. 
Existing methods mainly exploit context information for policy adaptation, either by conditioning a shared policy on observable task information \cite{sodhani2021multi}, composing task-specific policies from shared parameter structures \cite{sun2022paco}, or selecting informative source contexts, training multiple source policies, and transferring them to target \cite{cho2024model,zhou2026structure}. 

Existing curriculum methods commonly organize progression over scalar variables, goal spaces or predefined task sets. While contextual RL methods such as CARE and PaCo primarily address policy sharing and composition, ACRL explicitly models interacting task dimensions to organize the training
distribution, complementing this with state-dependent policy adaptation.

%% file: Sections/Problem_Formulation.tex
\subsection{Complex Coverage Path Planning}
We study Complex Coverage Path Planning (CCPP), a family of coverage tasks with varying irregular geometries and spatiotemporally heterogeneous environmental dynamics. Formally, an agent operates in a continuous workspace $\mathcal{W}\subset\mathbb{R}^2$ and has a circular coverage footprint of radius \(\mu\). 
Starting from $p_0\in \mathcal{W}$, it generates a partial trajectory $\tau_{0:t}=\{p_i\}_{i=0}^{t}, \ p_i\in \mathcal{W}$. The region covered at time $t$ is $\mathcal{U}_t(\tau)
\!=\!\left\{x\in \mathcal{W} \,\middle|\,\exists i\leq t, \ \lVert p_i-x\rVert_2 \le \mu\right\}$ and the coverage ratio is defined as $\operatorname{cov}_t(\tau)=\operatorname{Area}(\mathcal{U}_t(\tau)) / {\operatorname{Area}(\mathcal{W})}$. 
For a target coverage ratio $\kappa\in(0,1)$, the stopping time $T_\kappa(\tau)=\inf\{t\geq0\mid \operatorname{cov}_t(\tau)\geq\kappa\}$. 
The goal is to learn a policy that reaches this coverage-defined terminal condition with low traversal cost and generalizes across instances with varying geometry and environmental dynamics.

\noindent\textbf{1) Workspace Geometry Complexity.} 
Workspace geometry often exhibits elongated regions, narrow passages, concavities, and nontrivial topology, inducing structural constraints on feasible trajectories. To quantify this, we introduce \emph{Topological Branching Complexity (TBC)}. Following~\cite{aakerblom2012comprehensive}, let $Q=\{q_i\}_{i=1}^{K}$ be the medial-axis skeleton of $\mathcal{W}$, where each segment $q_i$ is associated with a length $L_i$ and a minimum local width $w_i$. We define TBC as:
\begin{equation}
\mathrm{TBC}(\mathcal{W}) = s_{\mathrm{TBC}} \cdot \frac{1}{\sqrt{\mathrm{Area}(\mathcal{W})+\varepsilon_A}} \sum_{i=1}^{K} \frac{L_i^2}{w_i},
\label{eq:tbc}
\end{equation}
where $s_{\mathrm{TBC}}$ is a scaling factor, $\varepsilon_A>0$ ensures numerical stability and the area normalization makes TBC approximately invariant
to uniform spatial scaling. TBC reflects the density of topological junctions and  narrow corridors, rather than mere workspace size 
(see Appendix~\ref{sec:tbc} for more details).

\noindent\textbf{2) Environmental Dynamics Complexity.}
Environmental dynamics, such as wind or ocean currents, are represented by a time-varying flow field $\omega_t (p_t)$. They induce position- and direction-dependent traversal costs, such that identical geometric motions result in disparate energy expenditures, as the effective cost is a function of the underlying flow vectors. To quantify this difficulty, we define \emph{Spatiotemporal Heterogeneity Complexity (SHC)} inspired by \cite{li2023comprehensive} based on the local flow intensity $m_{i,t}$ and directional variation (e.g., vorticity) $\zeta_{i,t}$ over a fixed environmental
horizon of $H_\omega$ steps by partitioning the workspace into $\mathscr{N}$ grids:
\begin{equation}
\mathrm{SHC}(\omega)
=
\frac{1}{H_\omega\mathscr{N}}
\sum_{t=0}^{H_\omega-1}
\sum_{i=1}^{\mathscr{N}}
\left(
|\zeta_{i,t}|
\cdot
\frac{m_{i,t}}{\max_j(m_{j,t})+\epsilon_m}
\right).
\label{eq:shc}
\end{equation}

Here, $m_{i,t}=\sqrt{u_{i,t}^2+v_{i,t}^2}$
and $\zeta_{i,t}=\partial_x v_t-\partial_y u_t$
denote the flow magnitude and vorticity,
respectively. 
SHC characterizes intensity-weighted spatial heterogeneity
over a fixed environmental horizon, rather than temporal order
or absolute traversal difficulty.
The one-step cost $e(\tau_{t:t+1};\omega_{t:t+1})$ is computed
via a power-output model (Appendix~\ref{sec:shc}).

\noindent\textbf{Optimization Objective.}
Let $\mathcal{C}$ denote the context space and $p_{\mathcal{C}}$ its sampling distribution. Each context $c =(\mathcal{W}_c,\omega^c) \in\mathcal{C}$ specifies a workspace $\mathcal{W}_c$ and an environmental dynamics process $\omega^c=\{\omega^c_t\}_{t\geq0}$. Here, \(\omega^c\) is the process governing the evolution of the environmental field, rather than a future realization revealed to the policy. For a trajectory generated by policy \(\pi\) in context \(c\), CCPP is evaluated as a stochastic shortest-path problem (SSP):
\begin{equation}
\label{eq:ccpp_objective}
\min_{\pi}\; J_{\mathrm{task}}(\pi)
=\mathbb{E}_{c\sim p_{\mathcal{C}}}
\left[
\mathbb{E}_{\tau\sim\mathbb{P}^{\pi}_c}
\left[
\sum_{t=0}^{T_\kappa(\tau)-1}
e\!\left(
\tau_{t:t+1};
\omega^c_{t:t+1}
\right)
\right]
\right].
\end{equation}
where $e(\tau_{t:t+1};\omega^c_{t:t+1})$ is the one-step traversal cost and $\mathbb{P}^{\pi}_c$ is the trajectory distribution induced by executing $\pi$ in context $c$. 
The SSP objective is defined over trajectories reaching
the target coverage ratio. In practice, rollouts are subject
to the termination criteria specified in Section~5,
and non-completions are reported as failures.

\subsection{Contextual MDP Formulation}
\label{sec:cmdp}
CCPP is an online sequential decision-making problem, where motion outcomes and traversal costs depend on workspace geometry and time-varying environmental dynamics. We model CCPP as a Contextual Markov Decision Process (CMDP) \cite{hallak2015contextual}, $\mathcal{M}=\{\mathcal{M}_c\}_{c\in\mathcal{C}},
\mathcal{M}_c=(\mathcal{S},\mathcal{A},\mathcal{P}_c, \mathcal{R}_c,\rho_c)$, 
where an episode-level context \(c\sim p_{\mathcal C}\) determines
the workspace and the dynamics process.

\noindent\textbf{State.} 
We define the formal state $s_t\in\mathcal{S}$ as an augmented coverage-planning state containing the agent configuration, the accumulated covered region $\mathcal{U}_t(\tau)$, the recursively updated path-memory state, workspace geometry and feasibility information from $\mathcal{W}_c$, the current environmental state $\omega_t^c$ and the time index. Since the coverage and path-memory components are updated recursively, the full trajectory history is not required.  
In implementation, the policy acts on an egocentric observation
$o_t$ derived from $s_t$ (Section~4.3), rather than the full
Markov state. The observation is not assumed to be Markov-sufficient,
and future environmental fields are excluded.

\noindent\textbf{Action.} 
At step $t$, the policy outputs a continuous control $a_t\in\mathcal{A}$, i.e., linear and angular velocities. Conditioned on $c$, the agent motion and environmental process evolve from current states, and the covered region and path memory are updated recursively, yielding  $\Pr(s_{t+1}\mid s_{0:t},a_{0:t},c) =\mathcal{P}_c(s_{t+1}\mid s_t,a_t)$ with $s_0\sim\rho_c$. 
The augmented state is thus sufficient for the context-conditioned transition process (see Appendix~\ref{sec:markov-property} for a formal justification).

\begin{figure*}
  \includegraphics[width=0.98\textwidth]{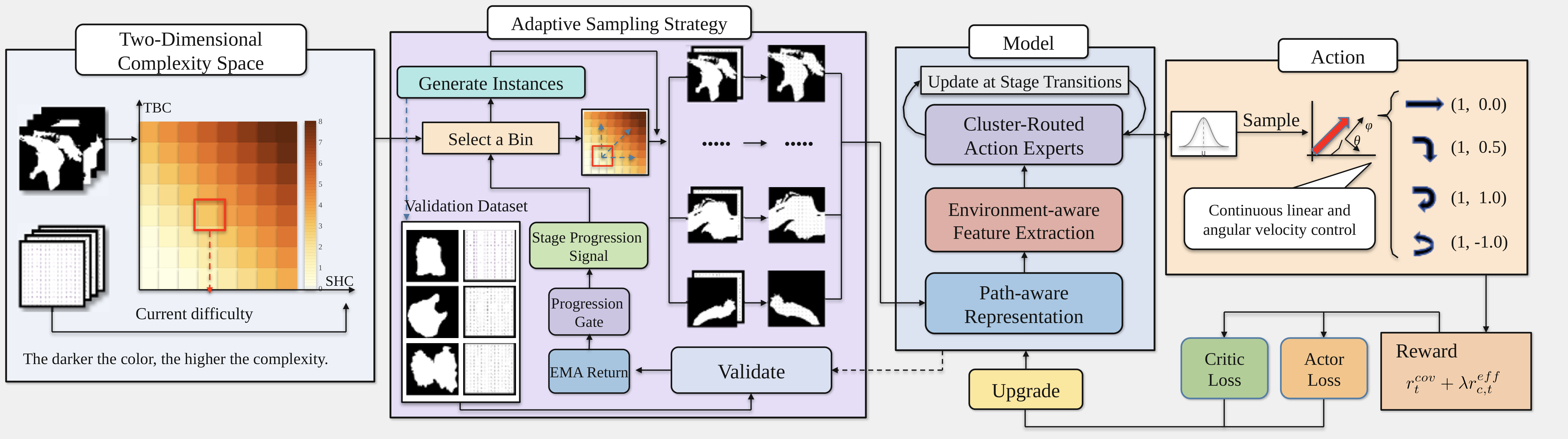}
  \caption{Overall framework of ACRL. Adaptive curriculum learning organizes training over a 2D context space to improve learning efficiency and stability, while the context-aware policy enhances behavioral adaptation within a unified policy.
  }
  \Description{Framework.}
  \label{fig:framework}
\end{figure*}

\noindent\textbf{Reward.} For policy training, we define a dense stepwise shaping reward that encourages both coverage progress and environment-adaptive efficiency:
\begin{equation}
r_c(s_t,a_t,s_{t+1})
=r^{\mathrm{cov}}_t+\lambda r_{c,t}^{\mathrm{eff}},
\qquad
r_{c,t}^{\mathrm{eff}}=e_{\mathrm{base}}(a_t)
-e(a_t,\omega^c_t),
\end{equation}
where $r_t^{\mathrm{cov}}$ rewards newly covered area and penalizes redundant traversal (see Appendix \ref{sec:reward} for details), $\lambda>0$ balances coverage progress and traversal efficiency. $e(a_t,\omega^c_t)$ and $e_{\mathrm{base}}(a_t)$ denote the traversal costs with and without environmental forcing. A positive $r^{\mathrm{eff}}_{c,t}$ rewards cost-saving maneuvers such as exploiting favorable dynamics. 
The episodic discounted return $R_c$ is defined as:
\begin{equation}
R_c(\tau) = \sum_{t=0}^{T_\kappa(\tau)-1}
\gamma^t r_c(s_t,a_t,s_{t+1}).
\end{equation}
This discounted shaping return with $\gamma<1$ is an optimization surrogate for policy training. All reported solution-quality results are computed using the traversal-cost objective in Eq.~(\ref{eq:ccpp_objective}).

%% file: Sections/Methodology.tex

\subsection{Framework Overview}

The primary learning challenge in CCPP is to learn a unified policy over a structured family of contexts whose geometries and dynamics induce substantial variation in state distributions and learning difficulty, while also affecting the relative effectiveness of different decision tendencies. Directly training on an unstructured mixture of such contexts may lead to unstable and inefficient optimization. At the policy level, heterogeneous task conditions may favor different action tendencies, while shared optimization may average these signals into a dominant behavioral bias that is adequate on average but insufficiently flexible across the task family.


To address this challenge, we propose Adaptive Curriculum Reinforcement Learning (ACRL), a structured multi-context RL framework that coordinates adaptation at both the task-distribution and policy levels. As illustrated in Figure~\ref{fig:framework}, ACRL first organizes training contexts within an interpretable two-dimensional complexity space induced by TBC and SHC. Based on real-time learning feedback, it progressively expands the training distribution toward more complex scenarios, helping stabilize policy optimization under heterogeneous learning difficulty. 
At the policy level, ACRL employs a context-aware architecture composed of Path-Aware Representation (PAR), Environment-Aware Feature Extraction (EAFE), and Cluster-Routed Action Experts (CRAE). 
PAR encodes coverage evolution and path-dependent preferences, while EAFE conditions spatial feature extraction on the current environmental dynamics. Built on their fused representation, CRAE uses a cluster-routed mixture-of-experts module to select and aggregate experts, enabling the unified policy to express diverse action tendencies as coverage progress and environmental conditions evolve. 

The two mechanisms therefore address complementary aspects of structured task variation. The curriculum regulates the episode-level distribution of training contexts, whereas CRAE provides decision-level behavioral flexibility within the unified policy. Together, ACRL facilitates learning robust policies and adaptive coverage behavior across varying contexts.

\subsection{Adaptive Curriculum Policy Training} 

\noindent\textbf{Complexity Space.} 
For a context $c=(\mathcal W_c,\omega^c)\in\mathcal{C}$, we define its complexity descriptor as $\boldsymbol\xi(c)
=\big(\text{TBC}(\mathcal W_c), \text{SHC}(\omega^c)\big)\in\Xi,
\  \Xi=[0,\xi_{\max}]^2$, where $\text{TBC}(\mathcal W_c)$ and $\text{SHC}(\omega^c)$ are continuous measures of geometry- and environment-induced complexity, respectively. 
The curriculum defines an ordered sequence of rectangular regions \(\{B_1,\ldots,B_N\}\) within \(\Xi\). We adopt a diagonal curriculum with
$B_n=[n-1,n]\times[n-1,n]$, increasing both complexities jointly.
The two-dimensional space also allows asymmetric curricula,
while the adaptive progression rule determines when to advance
along the prescribed path. The complexity descriptors are used to organize task sampling rather than as direct inputs to the policy.

\noindent\textbf{Adaptive Sampling Strategy.} 
ACRL regulates curriculum progression across complexity regions based on real-time learning feedback. 
Let $n\in\{1,\dots,N\}$ be the active stage. Every $E_{\mathrm{val}}$ environment steps, the policy is evaluated
on a validation set $D^n_{\mathrm{val}}$ sampled from $B_n$.
Let $\bar R_j$ denote the exponential moving average of validation
return at the $j$-th validation within the current stage.
Relative learning progress is measured by
$\eta_j=\frac{\bar R_j-\bar R_{j-1}}
{|\bar R_{j-1}|+\epsilon_{\mathrm{prog}}}$, where \(\epsilon_{\mathrm{prog}}>0\) ensures numerical stability. 
The progression gate $G_j\in\{0,1\}$ opens after an initial
improvement ($\eta>\delta$) followed by $k$ consecutive
validations with $|\eta|<\delta$.
Further improvement or regression outside this band resets
the plateau counter.
The curriculum stage is updated by
\begin{equation}
n^+=\min\left(n+(1-\chi_j)G_j,N\right),
\label{eq:task_selecting}
\end{equation}
where $\chi_j=1$ if, at the stage limit $J_{\max}$,
the EMA return has dropped by more than $\delta_{\mathrm{rb}}$
relative to its stage-best value, and $\chi_j=0$ otherwise.
When $\chi_j=1$, the best checkpoint is restored.
Validation statistics are reset upon stage transition. The hyperparameters are summarized in Table~\ref{tab:hyperparameters}.

\noindent\textbf{RL Algorithm and Loss Function.} 
We optimize the policy $\pi_\theta$ using Soft Actor-Critic (SAC) algorithm \cite{SAC}, whose maximum-entropy objective facilitates robust exploration across diverse contexts. 
SAC maintains a stochastic policy $\pi_\theta(a|o)$ and twin critic $Q_{\phi_1}, Q_{\phi_2}$. 
A single FIFO replay buffer $\mathcal{D}$ is retained across all curriculum stages and is not reset when the curriculum advances. New transitions are collected from the active distribution, while older transitions are gradually overwritten. Consequently, each mini-batch forms an empirical mixture of the current and recently encountered context distributions (see Appendix~\ref{sec:algorithm} for the training algorithm). The critics are trained by minimizing the soft Bellman residual:
\begin{equation}
\begin{gathered}
\mathcal{L}_Q(\phi_i)=
\mathbb{E}_{(o,a,r_c,o')\sim\mathcal{D}}
\Big[\big(Q_{\phi_i}(o,a)-y\big)^2\Big],
\quad i\in\{1,2\},\\
y=r_c+\gamma\Big(
\min_{j=1,2}Q_{\bar{\phi}_j}(o',a')
-\alpha\log\pi_\theta(a'|o')\Big),
\label{eq:critic}
\end{gathered}
\end{equation}
where $a'\sim\pi_\theta(\cdot|o')$, \(\alpha\) is the entropy temperature and $\bar{\phi}_j$ denotes the target critic parameters. The temperature is automatically adjusted toward a target entropy following standard SAC. 

The policy is optimized to maximize the expected Q-value while maintaining high entropy:
\begin{equation}
\mathcal{L}_\pi(\theta) = \mathbb{E}_{(o,\cdot,\cdot,\cdot)\sim D,\,a\sim\pi_\theta (\cdot\mid o)}
[ \alpha \log \pi_\theta(a|o) - \min_{i=1,2} Q_{\phi_i}(o,a) ],
\label{eq:actor}
\end{equation}

\begin{figure}[t]
  \includegraphics[width=0.493\textwidth]{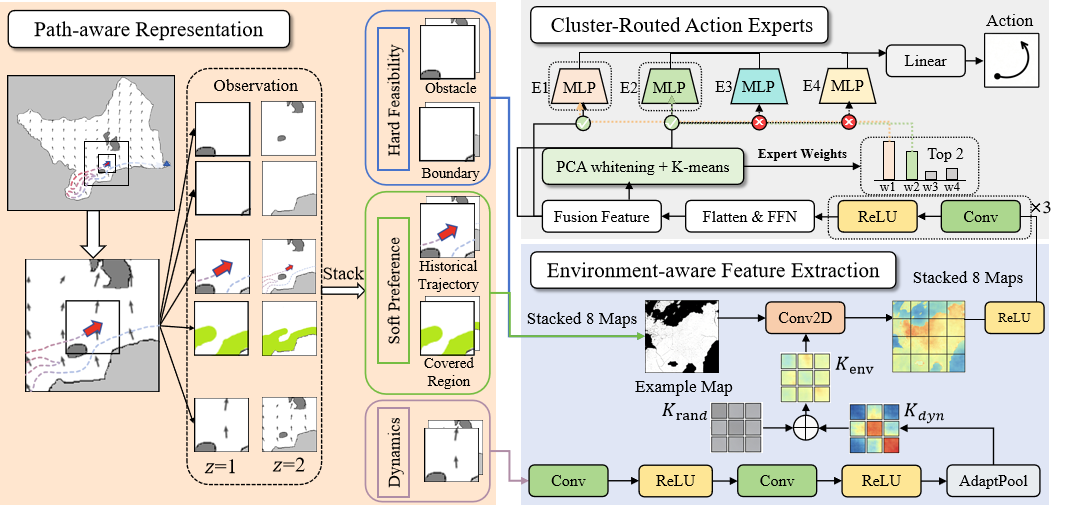}
  \caption{
  Context-aware policy architecture with $Z=2$. PAR separates hard feasibility from soft preferences, EAFE conditions features on current dynamics, and CRAE sparsely routes fused features to experts for adaptive behavior.
  }
  \label{fig:model}
\end{figure}

\subsection{Context-aware Policy Network} 
To balance coverage progress and environment-dependent efficiency, we design a \emph{context-aware} policy network that incorporates four stages: path-aware state representation, environment-conditioned feature extraction, shared feature fusion and cluster-routed expert aggregation, as shown in Figure \ref{fig:model}.

\noindent{\textbf{Path-aware Representation (PAR).}} 
Existing RL-based CPP methods often treat obstacles, boundaries, and coverage status as homogeneous spatial channels \cite{jonnarthlearning2025}. This design obscures the distinction between \emph{hard feasibility}, which determines whether a region can be traversed, and \emph{soft preference}, which indicates whether traversing a feasible region is desirable. Moreover, omitting fine-grained trajectory history may cause repetitive local backtracking \cite{carvalho2025deep}.

To address these issues, we explicitly disentangle \emph{hard feasibility} from \emph{soft, path-dependent preferences}. At step $t$, the policy receives multi-scale egocentric maps centered at the agent position $p_t$. Each scale uses the same grid size but an increasing spatial extent, preserving fine local information while providing broader spatial context \cite{klamt2018planning}. The resulting observations are $X_t=\{X_t^{\mathrm{Hard},z},X_t^{\mathrm{Soft},z}\}_{z=1}^{Z}$, where $Z$ is the number of scales. The \emph{hard feasibility maps} $X_t^{{\text{Hard}}, z}$ encode obstacles and workspace boundaries, while the \emph{soft preference maps} $X_t^{{\text{Soft}}, z}$ encode accumulated coverage and trajectory recency.
To account for recent historical actions, the path-memory channel is defined as $\mathcal{Y}_t(x) = \sum_{i=0}^t \Gamma^{t-i} \cdot \mathbb{I}(\lVert x-p_i\rVert_2\leq\mu)$, where $\mu$ is the coverage-footprint radius and
$\Gamma=0.95$ controls temporal decay.
Since \(\mathcal Y_t\) can be updated recursively as part of the Markov
state, it distinguishes recent visits from older coverage and helps discourage immediate backtracking.

\noindent{\textbf{Environment-aware Feature Extraction (EAFE)}.} 
Identical geometric actions may have different traversal costs under different environmental dynamics. EAFE therefore employs the current dynamics to modulate spatial feature extraction.

\emph{Environment Kernel Generation.} 
For scale $z$, we extract a local environment patch $\Omega_t^z = \mathrm{Crop}(\omega_t^c;\, p_t, s_\omega^z)$ aligned with the spatial maps. 
The patch is encoded by a lightweight convolutional encoder followed by adaptive average pooling as below,
\begin{equation}
K_t^{\mathrm{dyn},z}
= f_{\mathrm{ker}}(
\mathrm{AvgPool}\!\left[
\sigma(\mathrm{Conv}_2(\sigma(\mathrm{Conv}_1(\Omega_t^z))))
\right]),
\end{equation}
where $\sigma$ is ReLU activation function and \(f_{\mathrm{ker}}\) projects and reshapes the dynamics encoding into the kernel tensor for subsequent grouped convolution. 
To improve robustness and encourage exploration, we introduce a kernel-space stochastic component $K_t^{\mathrm{rand}} =  \beta^{\text{rand}}\odot\epsilon^{\text{rand}}, \ \epsilon^{\text{rand}} \sim\mathcal N(0,I)$ in the kernel space, where $\beta^{\text{rand}}$ is a learnable scaling tensor and \(K_t^{\mathrm{rand}}\) is shared across scales with the same kernel shape as
\(K_t^{\mathrm{dyn},z}\). 
The final environment-conditioned kernel is
\begin{equation}
    K_t^{\mathrm{env},z}  = K_t^{\mathrm{dyn},z} + K_t^{\mathrm{rand}}.
    \label{eq:environment-kernel}
\end{equation}

\emph{Scale-Wise Dynamic Modulation.}
For scale \(z\), the corresponding PAR map group is formed by
concatenating its hard- and soft-semantic maps. The
environment-conditioned kernel \(K_t^{\mathrm{env}, z}\) is applied
to the corresponding PAR map group:
\begin{equation}
    F_{t,0}^{z}
    =
    \sigma
    \left(
        \operatorname{Conv2D}
        \left((\text{Concat}(X_t^{\mathrm{Hard},z},X_t^{\mathrm{Soft},z}));
            K_t^{\mathrm{env},z}
        \right)
    \right),
    \label{eq:dynamic-modulation}
\end{equation}
This operation performs the initial fusion between the PAR maps and the environmental dynamics while preserving scale-specific spatial structure. The modulated maps are further refined by conventional convolutions that preserve the scale grouping:
\begin{equation}
    F_{t,\ell}^z =  \sigma (\operatorname{Conv}_{\ell} (F_{t,\ell-1}^z)),
    \qquad \ell=1,\ldots,L,
    \label{eq:grouped-refinement}
\end{equation}
The resulting scale-specific features are flattened and projected
into a shared representation:
\begin{equation}
    f_t = \text{FFN}
    \left(
        \operatorname{Concat}
        \left(
            \left\{
                \operatorname{vec} (F_{t,L}^{z})
            \right\}_{z=1}^{Z}
        \right)
    \right)
    \in\mathbb R^{d_f},
    \label{eq:feature-fusion}
\end{equation}
The feature \(f_t\) jointly represents geometric feasibility, coverage evolution, path history, and environment-conditioned spatial structure. 

\noindent\textbf{Cluster-Routed Action Experts (CRAE).} 
Structured task variation may favor different behaviors as coverage progress, geometry, and environmental dynamics evolve. CRAE therefore introduces a cluster-routed mixture-of-experts module over the fused representation \(f_t\). State-dependent routing allows different local regions within the same map to activate different experts, even under identical global TBC and SHC values.

Using features collected from recent training interactions, CRAE applies PCA whitening to the current feature:
\begin{equation}
    \widetilde{f}_t = P(f_t-\bar{\mu}),
    \label{eq:pca-whitening}
\end{equation}
where $\bar{\mu}$ and \(P\) denote the feature mean and whitening transformation maintained for the current curriculum stage. 
K-means is then fitted in the whitened feature space using \(M\) clusters,
yielding centers \(\{\nu_m\}_{m=1}^{M}\), each associated with one expert \(E_m\). The routing logit for expert \(m\) is defined by the negative squared distance to its corresponding center:
\begin{equation}
    g_{t,m}
    =
    -
    \left\|
        \widetilde{f}_t-\nu_m
    \right\|_2^2,
    \qquad
    m=1,\ldots,M.
    \label{eq:distance-logit}
\end{equation}
Thus, experts associated with closer cluster centers receive larger
routing logits. CRAE retains the \(K\) experts with the largest logits, normalizes their logits using Softmax, and aggregates their outputs:
\begin{equation}
    h_t
    =
    \sum_{m\in\mathcal I_t}
    \frac{
        \exp(g_{t,m})
    }{
        \sum_{j\in\mathcal I_t}\exp(g_{t,j})
    }
    E_m(f_t),
    \qquad
    \mathcal I_t
    =
    \operatorname{TopK}(g_t),
    \label{eq:expert-aggregation}
\end{equation}
The aggregated representation parameterizes the stochastic
action policy via a linear output layer:
\begin{equation}
    [\boldsymbol{\psi}_t,\log \boldsymbol{\upsilon}_t]
    = W_a h_t+b_a,
    \qquad
    a_t \sim
    \tanh\mathcal{N}
    \left(
        \boldsymbol{\psi}_t,
        \operatorname{diag}(\boldsymbol{\upsilon}_t^2)
    \right),
    \label{eq:action-output}
\end{equation}
where \(\boldsymbol{\psi}_t\) and \(\boldsymbol{\upsilon}_t\)
denote the action mean and standard deviation. 
The PCA transformation and K-means centers are fitted outside SAC optimization and remain fixed within each curriculum stage. The actor (including the selected experts) and critics are optimized by SAC gradients, without differentiating through discrete Top-$K$ selection. 
The router is initialized using warm-up features
from $B_1$ and refreshed only at curriculum transitions
using shared replay and new-region features, with
K-means warm-started from the previous centers to
maintain cluster-expert correspondence. 
This stage-wise update balances routing stability and adaptation
to distribution shifts (Appendix~\ref{sec:CRAE}).

\begin{table*}[t]
\caption{Comparison results for reaching 90\% and failure rates across representative context regions.}
\centering
\renewcommand\arraystretch{0.95}
\resizebox{0.99\textwidth}{!}{
\begin{threeparttable}
\begin{tabular}{cl||cccccccccccc|cc}
\toprule
\multicolumn{2}{c||}{\multirow{2}{*}{Method}} & \multicolumn{2}{c}{[TBC-2, SHC-2]$^\ddagger$} & \multicolumn{2}{c}{[TBC-2, SHC-7]$^\ddagger$} & \multicolumn{2}{c}{[TBC-4, SHC-5]$^\ddagger$}  & \multicolumn{2}{c}{[TBC-5, SHC-4]$^\ddagger$} & \multicolumn{2}{c}{[TBC-7, SHC-2]$^\ddagger$} & \multicolumn{2}{c|}{[TBC-8, SHC-8]$^\ddagger$} & \multicolumn{2}{c}{Avg. Cost}   \\
\multicolumn{2}{c||}{} & $C_{90}$ & Fail.  & $C_{90}$ & Fail. & $C_{90}$ & Fail. & $C_{90}$ & Fail. & $C_{90}$ & Fail. & $C_{90}$ & Fail. & $C_{90}$ & Fail. \\
\midrule 
& BCD \cite{choset1998coverage} & 320±2.5  &  2\% &  710±9.2 &   3\%   & 777±9.2 & 4\% & 982±11.8  &  6\%  &  1196±10.3 &  8\% & 1715±23.7 & 15\%    & 950.0±10.3 & 6\% \\
& BCD-A \cite{zhao2024energy} & 283±2.1  &  1\%  &  673±7.5 &  2\%    & 726±8.7 & 3\% & 884±8.9  &  5\%  &  1082±9.4 &  7\%  & 1579±21 & 12\%  & 871.1±9.8 & 5\% \\
& TSP \cite{bormann2018indoor} & 657±5.7  &  2\%  &  1134±13.3 &  3\%    & 1404±15.5 & 4\% & 2038±21.8  &  5\%  &  2599±22.1 & 7\% & 3456±51.0  &  12\%    & 1881.3±22.2 & 6\% \\
\midrule
& RL-CPP \cite{jonnarthlearning2025} & 306±2.6  &  1\%  &  624±5.7 &  0\%    & 677±6.9 & 1\% & 856±10.1  &  1\%  &  990±8.0 &  2\%    & 1464±19.7 & 4\% & 819.5±9.5 & 1\%  \\
& RL-CPP-A & 282±2.2  &  1\%  &  597±5.2 &  1\%    & 635±6.6 & 1\% & 777±8.1  &  2\%  &  996±7.2 &  2\%    & 1359±17.3 & 4\% & 774.3±7.5 & 2\% \\
& MHA-CPP-A \cite{vaswani2017attention} & 325±2.5  &  1\%  & 596±6.7  &  1\%    & 637±5.8  &  2\% & 820±9.0  &  2\%  & 983±7.7  &  3\%   & 1350±19.0  &  8\% & 785.1±7.6  &  3\% \\
& ACRL  & \textbf{264±2.3}  &  \textbf{0\%}  &  \textbf{594±6.3} &  \textbf{0\%}    & \textbf{617±5.8 } & \textbf{0\%} & \textbf{746±8.4}  &  \textbf{1\%}  &  \textbf{882±7.6 } &  \textbf{1\%}    & \textbf{1297±18.7} & \textbf{3\%} & \textbf{733.3±7.9} & \textbf{1\%}  \\  
\bottomrule
\end{tabular}
\begin{tablenotes}
    \item \textbf{Bold} indicates the best performance among all methods. 
    \item[$\ddagger$] $\mathrm{TBC}\text{-}i$ and $\mathrm{SHC}\text{-}j$ denote ordered geometry- and dynamics-induced complexity levels corresponding to regions $[i-1,i] \times [j-1,j]$.
\end{tablenotes}
\end{threeparttable}
\label{tab:maintable}}
\end{table*}

%% file: Sections/Experiments.tex
In this section, we evaluate ACRL on complex coverage-planning tasks with irregular workspace geometries and spatiotemporally heterogeneous environmental dynamics. The experiments examine the overall solution quality of ACRL, the effectiveness of its
task-distribution and policy-level adaptation mechanisms, and the resulting coverage behaviors across diverse contexts.

\noindent\textbf{Experimental Setups.} 
Both TBC and SHC are normalized to $[0,8]$. The curriculum follows $N=8$ diagonal stages, with advancement governed by Eq.~\eqref{eq:task_selecting}. 
Following \cite{jonnarthlearning2025}, we train ACRL using SAC with automatic temperature tuning for $8\times10^6$ environment steps, using a learning rate of $2 \times 10^{-5}$, a batch size of $256$, a replay buffer capacity of $5\times10^{5}$, a discount
factor of $\gamma=0.99$, and a reward trade-off coefficient $\lambda=3$. CRAE employs four action experts with Top-$2$ sparse routing. Training and validation instances are generated independently online from the active curriculum region. 
Instance generation details are provided in
Appendix~\ref{app:instance-generation}.
Unless otherwise specified, learning-based ablations use 5 independent 8M-step training runs. All variants within each table share the same held-out test set, while test sets may
differ across tables.

The agent has a circular coverage footprint with radius $\mu=4$ meters and receives $Z=2$ multi-scale egocentric maps with a scale ratio of four following \cite{klamt2018planning}. Each map contains $32\times32$ pixels, and the finest scale has a resolution of one meter per pixel, corresponding to a $32\times32$-meter field of view. An episode terminates when the target coverage ratio is reached or when no new area is covered for 1,000 consecutive steps. All experiments are conducted on an NVIDIA RTX 4090 GPU with an AMD EPYC 7B13 CPU.

\noindent\textbf{Baselines.} We compare ACRL with 1) classical heuristic methods, including Boustrophedon Cellular Decomposition (BCD)~\cite{choset1998coverage}, its environment-aware extension BCD-A~\cite{zhao2024energy}, and a waypoint-based TSP planner~\cite{bormann2018indoor}; and 2) RL-based CPP methods, including RL-CPP, the state-of-the-art RL method for online CPP \cite{jonnarthlearning2025}; RL-CPP-A, which augments RL-CPP with the same environment-efficiency reward used by ACRL; and 
MHA-CPP-A, an attention-based policy~\cite{vaswani2017attention}
replacing our convolutional feature extractor with four
multi-head attention layers (24 embedding dimensions,
four heads), while retaining the same training protocol. ACRL, RL-CPP, RL-CPP-A, and MHA-CPP-A use the same training protocol, allowing us to isolate the effects of curriculum organization and policy architecture.

\noindent\textbf{Evaluation Metrics.} We report the objective costs required to reach 90\%, 95\%, and 99\% coverage, denoted by $C_{90}$, $C_{95}$, and $C_{99}$, respectively. Costs are averaged over successful rollouts, while failure rates are computed over all rollouts. We additionally report failure-penalized $C_{90}$ by assigning the timeout cost to failed rollouts.

\begin{table}[ht]
\centering
\caption{Failure-penalized and near-full-coverage
evaluations. The baseline is RL-CPP-A except for
penalized $C_{90}$ at T8S8, where MHA-CPP-A is used.}
\label{tab:robustness}
\small
\setlength{\tabcolsep}{4pt}
\begin{tabular}{lcc}
\toprule
Region & Baseline & ACRL \\
\midrule
\multicolumn{3}{l}{
\textit{Failure-penalized $C_{90}$ (success-only $\to$ penalized)}} \\
Avg. & $774.3\to778.7$ & $733.3\to735.6$ \\
T8S8 & $1350\to1377.0$ & $1297\to1306.7$ \\
\midrule
\multicolumn{3}{l}{
\textit{Near-full coverage ($C_{99}$/failure rate)}} \\
T2S7 & 711.2/3\% & \textbf{703.8}/2\% \\
T7S2 & 1158.3/8\% & \textbf{1081.4}/5\% \\
T8S8 & 1690.1/11\% & \textbf{1598.9}/8\% \\
Avg. & 1186.5/7.3\% & \textbf{1128.0}/5.0\% \\
\bottomrule
 \vspace{-5pt}
\end{tabular}
\end{table}

\begin{table}[t]
\centering
\caption{Cross-generator and OSCAR evaluations. Each entry reports $C_{90}$/failure rate.}
\label{tab:cross_generator}
\small
\setlength{\tabcolsep}{4pt}
\begin{tabular}{llcc}
\toprule
Geometry & Dynamics & RL-CPP-A & ACRL \\
\midrule
ID & ID & 1359/4\% & \textbf{1297}/3\% \\
OOD & ID & 1571/11\% & \textbf{1458}/9\% \\
ID & OOD & 1685/6\% & \textbf{1564}/4\% \\
OOD & OOD & 2093/14\% & \textbf{1942}/11\% \\
\midrule
ID & OSCAR & 1067/5\% & \textbf{1023}/4\% \\
Real & OSCAR & 1512/14\% & \textbf{1456}/12\% \\
\bottomrule
\end{tabular}
\end{table}

\vspace{-2mm}
\subsection{Comparison Analysis} 
\label{sec:main_comparison}
Table~\ref{tab:maintable} compares $C_{90}$ and failure rates across six representative context regions. Each pair $(\mathrm{TBC}\text{-}i,\mathrm{SHC}\text{-}j)$ denotes the rectangular subset $[i-1,i]\times[j-1,j]$ in the context space. 
For each region, all methods are evaluated on the same 50 randomly sampled instances. We report the mean and standard deviation over 5 independent runs, corresponding to independent training seeds for learning-based methods and independent solver trials for
heuristic methods. Failure rates are computed over all rollouts. 
The selected settings include both regions along the diagonal
curriculum path and off-diagonal regions with imbalanced geometry-
and dynamics-induced complexities, evaluating generalization
beyond the training path within the same generator family.

As shown in Table~\ref{tab:maintable}, ACRL achieves the lowest $C_{90}$ and the (tied-)lowest failure rate across all evaluated regions, also with the best average performance overall. Among heuristic baselines, TSP incurs consistently high objective costs, reflecting its limited ability to adapt to local coverage states and environmental dynamics. BCD-A consistently outperforms BCD, indicating that incorporating even limited awareness of environmental dynamics yields benefits over purely geometry-driven sweeping. Among RL-based methods, RL-CPP-A reduces the average $C_{90}$
relative to RL-CPP, supporting the effectiveness of the
environment-efficiency reward.
MHA-CPP-A is generally more competitive than heuristic baselines, but remains inferior to ACRL in both traversal cost and robustness across all regions. These results show that ACRL provides consistently efficient and robust coverage throughout the structured context space. 

\noindent\textbf{Robustness and Higher Coverage Targets.} Table~\ref{tab:robustness} examines the robustness of ACRL under failure-aware evaluation and near-full coverage requirements.
The failure-penalized evaluation on 20 instances per region and 5 seeds shows that including failed rollouts increases ACRL's cost advantage over the strongest baseline from 41.0 to 43.1 on average and from 53.0 to 70.3 in T8S8.
At 99\% coverage, ACRL reduces the average cost from 1186.5 to 1128.0 and the failure rate from 7.3\% to 5.0\% relative to RL-CPP-A.
Additional evaluations at 95\% coverage against all baselines across the same context regions as Table~\ref{tab:maintable} further confirm ACRL's performance advantage, with a 6.3\% reduction in average cost over RL-CPP-A and the lowest average failure rate (Appendix~\ref{sec:maintable_c95}).

\noindent\textbf{Cross-generator Generalization.}
We evaluate zero-shot generalization to unseen geometry and
dynamics generators. ID denotes held-out instances from the
training generator families, while OOD uses unseen real-layout
geometries or analytic shear, vortex, and source--sink flows.
ID and OOD instances in the cross-generator evaluation are
matched in TBC and SHC to isolate generator shifts. We further evaluate simulated coverage under satellite-derived OSCAR ocean currents~\cite{dohan2021oscar} using both generated and real workspace geometries. 
As shown in Table~\ref{tab:cross_generator}, ACRL achieves
lower traversal costs and failure rates than RL-CPP-A
across all settings, including simultaneous geometry and
dynamics shifts and real workspace geometries with OSCAR-derived ocean currents. These results suggest that the learned policy captures transferable coverage regularities beyond the training generators. Additional evaluations on real workspace geometries with model-based dynamics and inference efficiency are provided in Appendices~\ref{sec:realworld} and~\ref{sec:inference}, respectively.


\begin{table}
\caption{Ablation study on CL for CCPP.}
\centering
\resizebox{0.46\textwidth}{!}{
\begin{tabular}{ccc|ccc}
\toprule
CL & TBC & SHC & [TBC-2, SHC-2] & [TBC-5, SHC-5] & [TBC-8, SHC-8]  \\ 
\midrule
$\checkmark$ & $\times$ & $\times$  &  316  & 881 &  1379    \\
$\checkmark$ & $\checkmark$ & $\times$  &  294  & 811 & 1317   \\
$\checkmark$ & $\times$ & $\checkmark$  &  271  & 802 &  1345    \\
$\checkmark$ & $\checkmark$ & $\checkmark$  &  \textbf{264}  & \textbf{799} &  \textbf{1297}   \\
\bottomrule
\end{tabular}
}
\label{tab:cl_our}
 \vspace{-12pt}
\end{table}

\subsection{Ablation Study}
\label{sec:main_ablation}

\noindent\textbf{Effects of Adaptive Curriculum Learning.}
We evaluate curriculum strategies for CCPP using $C_{90}$ on 20 instances per complexity region. Table~\ref{tab:cl_our} compares complexity-agnostic, single-axis, and two-dimensional adaptive curricula. Complexity-agnostic CL follows the predefined easy-to-hard stages of Jonnarth et al.~\cite{jonnarthlearning2025} with our adaptive progression rule. TBC-only and SHC-only curricula constrain sampling along their respective axes while leaving the other unconstrained. 
Under the same adaptive progression rule, organizing tasks along
either complexity axis reduces $C_{90}$ compared with
complexity-agnostic training, while joint organization achieves
the lowest cost across all evaluated regions. These results
demonstrate the complementary benefits of organizing tasks by
geometry- and dynamics-induced complexities. Additional curriculum ablations under geometry-induced complexity alone (classical CPP) are provided in Appendix~\ref{sec:classical-cl}.

We further compare ACRL with a matched eight-stage scalar curriculum using $d=(\mathrm{TBC}+\mathrm{SHC})/2$. Scalar aggregation can group contexts with distinct complexity profiles (e.g., T2S8 and T8S2) that impose different challenges on coverage decisions, potentially reducing the coherence of the training distribution within each stage. ACRL achieves lower $C_{90}$ across all evaluated regions (Table~\ref{tab:scalar_curriculum}), supporting the benefit of preserving distinct complexity axes for curriculum organization. 

\noindent\textbf{Validation of Complexity Measures.} 
Table~\ref{tab:tbc-shc-validation} examines whether TBC and SHC reflect empirical task difficulty. 
Increasing either complexity axis while fixing the other at level 5 increases both convergence steps and $C_{90}$.
Separate policies trained using alternative curriculum metrics and evaluated on the same 20 T5S5 instances further show that TBC and SHC provide better convergence efficiency and solution quality than simpler proxies. SHC nevertheless measures spatial heterogeneity rather than absolute traversal difficulty or temporal ordering. SHC boundary cases are further discussed in Appendix~\ref{sec:complexity-validation}. Instance-level Spearman correlations further support the validity of the complexity measures: TBC correlates with rollout steps ($\rho=0.48$, $n=73$, $p=2\times10^{-5}$), while SHC correlates with traversal-energy cost ($\rho=0.55$, $n=63$, $p=2.4\times10^{-6}$). Together with the controlled comparisons, these results support TBC and SHC as informative curriculum coordinates rather than exhaustive measures of task difficulty. Cross-stage evaluations in Appendix~\ref{sec:curriculum}
indicate retention of earlier-stage capabilities.

\begin{table}[t]
\centering
\caption{Scalar versus two-dimensional curricula ($C_{90}$).}
\label{tab:scalar_curriculum}
\begin{tabular}{lcccc}
\toprule
Curriculum & T2S8 & T8S2 & T8S8 & Avg. \\
\midrule
Scalar & 614 & 947 & 1336 & 965.7 \\
ACRL (2D) & \textbf{608} & \textbf{923} & \textbf{1297} & \textbf{942.7} \\
\bottomrule
\end{tabular}
\end{table}

\begin{table}[t]
\centering
\caption{Complexity validation and comparison with
alternative metrics. Each entry reports convergence
steps ($\times10^3$)/$C_{90}$. Convergence is measured
using the same EMA-based 5\% saturation criterion.}
\label{tab:tbc-shc-validation}
\label{tab:alternative-metrics}
\small
\setlength{\tabcolsep}{4pt}
\begin{tabular}{lccc}
\toprule
\multicolumn{4}{l}{\textit{Ordered complexity levels}} \\
Axis & Level 2 & Level 5 & Level 8 \\
\midrule
TBC & 1127/348 & 1873/802 & 3146/1055 \\
SHC & 1842/317 & 1896/798 & 2071/1114 \\
\midrule
\multicolumn{4}{l}{\textit{Alternative curriculum metrics}} \\
Axis & \multicolumn{2}{c}{Alternative metrics} & Proposed \\
\midrule
Geometry &
\shortstack{Perimeter\\1609/569} &
\shortstack{Area\\1571/544} &
\shortstack{TBC\\\textbf{1538/523}} \\
Dynamics &
\shortstack{Direction\\1572/541} &
\shortstack{Intensity\\1602/567} &
\shortstack{SHC\\\textbf{1538/523}} \\
\bottomrule
\end{tabular}
\end{table} 

\begin{table}[t]
\caption{Ablation study on components for CCPP.}
\centering
\resizebox{0.47\textwidth}{!}{
\begin{tabular}{cccc|ccc}
\toprule
CL & PAR & EAFE & CRAE & [TBC-2, SHC-2] & [TBC-5, SHC-5] & [TBC-8, SHC-8]  \\ 
\midrule
$\times$  & $\times$ & $\times$ & $\times$  &  439 &  877 &  1512   \\
$\checkmark$ & $\times$ & $\times$ & $\times$  & 407  &  837 &  1454  \\
$\checkmark$ & $\checkmark$ & $\times$ & $\times$ &  388 &  803 &  1393  \\
$\checkmark$ & $\times$ & $\checkmark$  & $\times$ &  366  &  757 &  1321  \\
$\checkmark$ & $\checkmark$ & $\checkmark$ & $\times$ & 353 &  734 &  1274  \\
$\checkmark$ & $\checkmark$ & $\checkmark$ & $\checkmark$ & \textbf{351} &  \textbf{702} &  \textbf{1209}  \\
\bottomrule
\end{tabular}
}
\label{tab:components}
\vspace{-4pt}
\end{table}
\noindent\textbf{Effects of Policy Components.}
Table~\ref{tab:components} evaluates adaptive CL, PAR, EAFE, and CRAE across three complexity regions. Adaptive CL improves over unstructured training, while PAR and EAFE provide complementary gains through path-dependent coverage reasoning and environment-conditioned feature extraction. Compared with the parameter-matched single-head variant (penultimate row), CRAE further reduces traversal costs, particularly at higher complexity. The full model performs best across all regions. Reward ablations in Appendix~\ref{sec:further_ablation} confirm the utility of the shaping terms. However, RL-CPP-A uses the same environment-efficiency term and remains inferior in Table~\ref{tab:maintable}, showing that reward design alone cannot explain ACRL's gains.

\noindent\textbf{Effects of Expert Routing.}
Table~\ref{tab:crae-ablation} compares routing strategies under the same curriculum, PAR, EAFE, and training protocol, with 20 test instances per region and 5 independent seeds. The matched MLP controls for model capacity, while uniform aggregation randomly selects two experts with equal weights. The neural gate is jointly optimized with the policy; the static router is fitted once without subsequent updates. Stage-wise routing achieves the lowest average $C_{90}$ (826.0), outperforming both neural (866.7) and static routing (842.7). These results support curriculum-aligned routing beyond increased capacity or expert decomposition. 
Routing stability and expert interventions are further analyzed in Appendix~\ref{sec:CRAE}.

\begin{table}[t]
\centering
\caption{Architecture and routing ablations of CRAE. All multi-expert variants use the same expert architecture and Top-$K$ sparsity.}
\label{tab:crae-ablation}
\resizebox{\columnwidth}{!}{%
\begin{tabular}{lccccc}
\toprule
Variant & Params (M) & T2S2 & T5S5 & T8S8 & Avg. \\
\midrule
Single MLP        & 3.13 & 550 & 808 & 1234 & 864.0 \\
Matched MLP       & 3.46 & 542 & 801 & 1236 & 859.7 \\
Uniform experts   & 3.46 & 562 & 821 & 1270 & 884.3 \\
Neural Top-$K$    & 3.48 & 536 & 780 & 1284 & 866.7 \\
Static router     & 3.46 & \textbf{525} & 795 & 1208 & 842.7 \\
Stage-wise router & 3.46 & 537 & \textbf{757} & \textbf{1184} & \textbf{826.0} \\
\bottomrule
\end{tabular}%
}
\end{table}

\begin{figure}[t]
  \centering
  \captionsetup{skip=2pt}
  \includegraphics[width=0.44\textwidth]{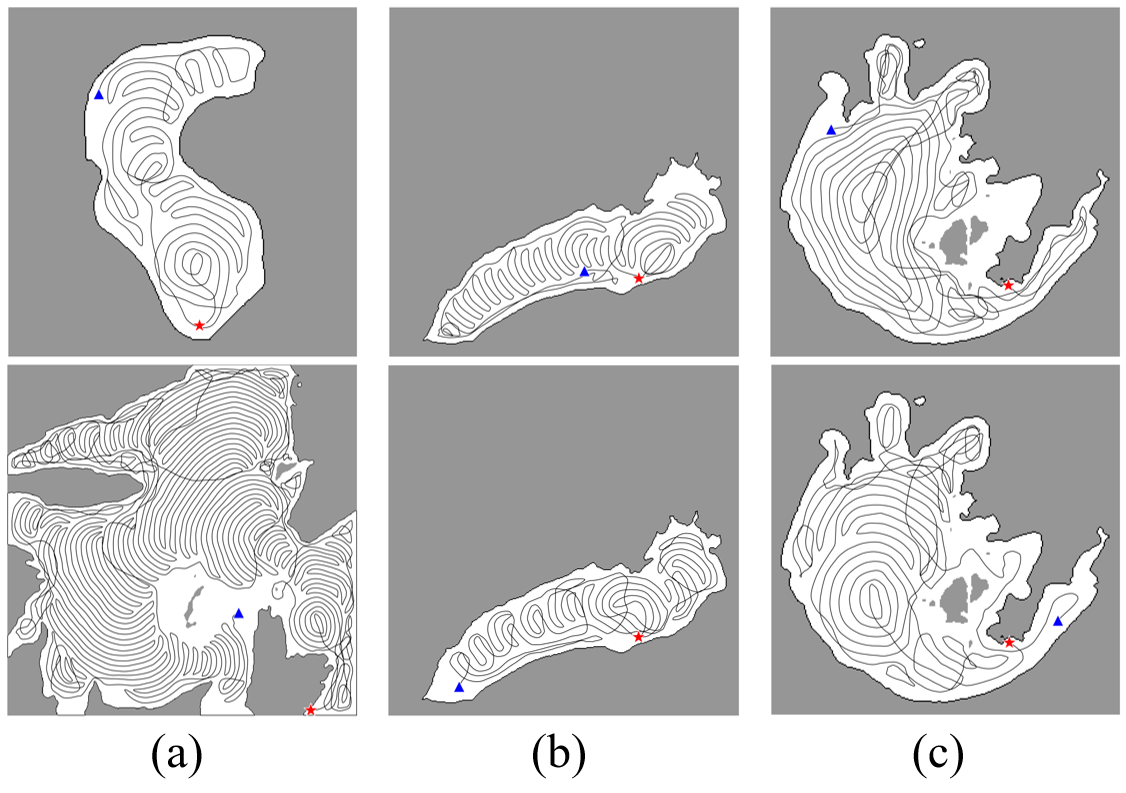}
  \caption{Behavioral adaptation across contexts.
  (a) Fixed SHC$=5$: TBC-2 (top) and TBC-8 (bottom).
  (b) Fixed TBC$=5$: SHC-2 (top) and SHC-8 (bottom).
  (c) Parameter-matched single head (top) versus CRAE (bottom).}
  \label{fig:behavior}
  \vspace{-3pt}
\end{figure}

\subsection{Behavioral Adaptation Across Contexts}
We examine whether ACRL adapts its coverage behavior across task contexts rather than relying on a single dominant pattern. Figure~\ref{fig:behavior} presents representative trajectories under controlled variations of geometry, environmental dynamics, and policy architecture. The red star and blue triangle denote the start and terminal positions. 

Figure~\ref{fig:behavior}(a) fixes SHC at level 5 and varies TBC from
level 2 to 8. Both trajectories exhibit mixed patterns, but
their spatial organization adapts to workspace geometry: broader
regions favor circling, whereas narrow branches and irregular
boundaries induce sweeping and boundary-following behavior. 
Figure~\ref{fig:behavior}(b) fixes TBC at level 5 and varies SHC from
level 2 to 8. Stronger environmental heterogeneity alters the
trajectory organization, producing more pronounced curved motion and
directional adjustments to accommodate spatially varying traversal
costs. These examples illustrate how ACRL adapts the mixture and placement
of local coverage patterns to both geometry- and dynamics-induced
variation.

Figure~\ref{fig:behavior}(c) compares a parameter-matched single action
head with ACRL using CRAE on the same context. The single-head
variant exhibits a more dominant circling tendency and repeatedly
applies similar local motions, while CRAE combines circling, sweeping, and boundary following according to local conditions. 
This comparison illustrates the behavioral flexibility enabled
by sparse expert routing under matched model capacity.
Composite-map experiments further support
state-dependent local adaptation under matched
global complexity (Appendix~\ref{app:dynamics_behavior}).

\subsection{Further Analysis and Discussions}

\begin{figure}[ht]
  \includegraphics[width=0.48\textwidth]{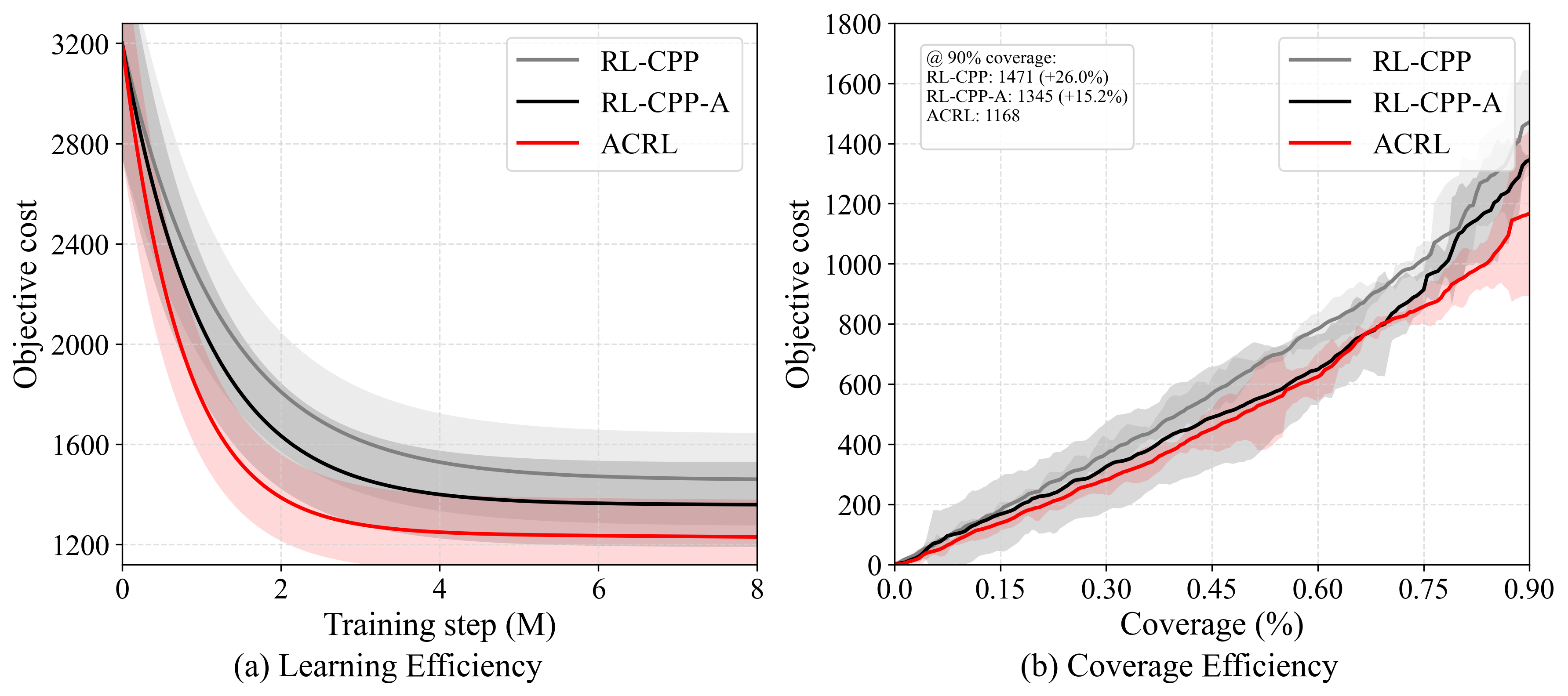}
  \caption{Learning efficiency and coverage efficiency comparison among RL-based methods. 
}
  \label{fig:efficiency_2}
\end{figure}

\noindent\textbf{Learning and Coverage Efficiency Analysis.} 
Figure~\ref{fig:efficiency_2} compares the learning and coverage efficiency of RL-based methods on 20 randomly generated instances from the high-complexity region $(\mathrm{TBC}\text{-}8,\mathrm{SHC}\text{-}8)$. 
Figure~\ref{fig:efficiency_2}(a) plots the training convergence curves. RL-CPP-A converges faster and to a lower final cost than RL-CPP, confirming the benefit of the environment-efficiency reward. ACRL converges substantially faster than both baselines and achieves the lowest final objective cost, demonstrating its advantage in accelerating training while improving solution quality. Figure~\ref{fig:efficiency_2}(b) plots cumulative traversal cost against coverage ratio. ACRL accumulates cost more slowly throughout the coverage process and maintains the lowest cost up to the target coverage ratio. Thus, ACRL simultaneously accelerates learning and sustains more cost-effective coverage progress even under high complexity.

\begin{figure}
  \includegraphics[width=0.49\textwidth]{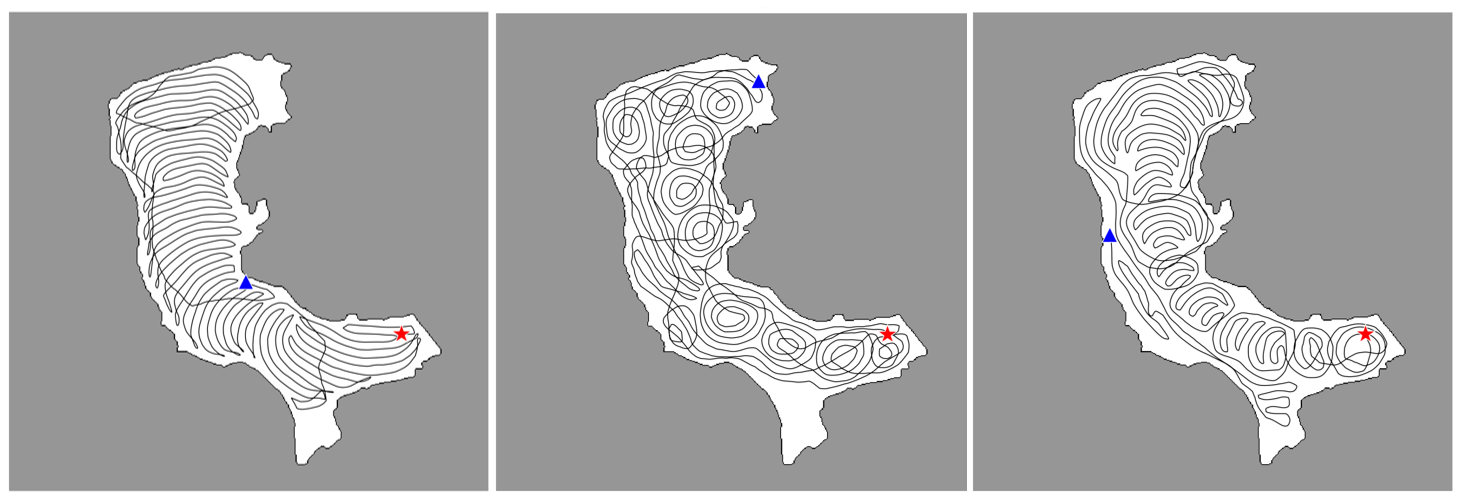}
  \caption{Effect of curriculum design on coverage patterns. From left to right: ACRL w/o SHC (cost 927), ACRL w/o TBC (cost 964), and full ACRL (cost 907). 
}
  \label{fig:CL_pattern}
   \vspace{-1mm}
\end{figure}

\noindent\textbf{Effect of curriculum design on coverage patterns.}
Figure~\ref{fig:CL_pattern} compares coverage trajectories on a representative T5S5 instance, with all variants reaching the same target coverage ratio. Without SHC (left), the policy favors geometry-driven sweeping. Without TBC (middle), curved and circular motions dominate, with less systematic geometric organization. The full ACRL curriculum (right) produces a mixed coverage pattern with the lowest cost, illustrating the benefit of jointly organizing geometry- and dynamics-induced variation.

\begin{figure}
  \includegraphics[width=0.49\textwidth]{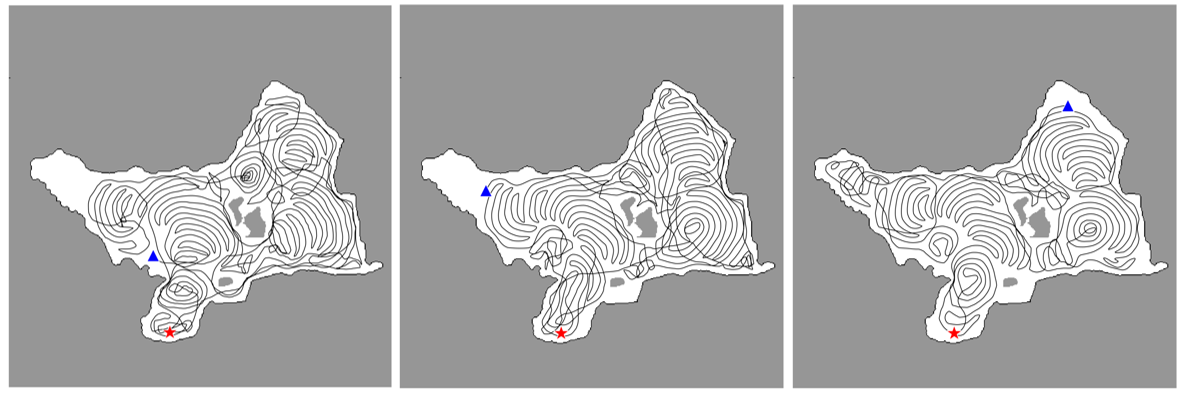}
  \caption{Effect of policy design on coverage patterns. From left to right: ACRL w/o PAR and EAFE (cost 1347), ACRL w/o PAR (cost 1292), and full ACRL (cost 1263). 
}
  \label{fig:pattern_policy}
   \vspace{-1mm}
\end{figure}

\noindent\textbf{Effect of policy design on coverage patterns.} 
Figure~\ref{fig:pattern_policy} further illustrates the impact of PAR and EAFE on \emph{local coverage behavior}, evaluated on a representative single instance at medium complexity. The effect of CRAE is analyzed separately in Figure~\ref{fig:behavior}(c). 
Without PAR and EAFE (left), the policy exhibits less structured trajectories with more local backtracking and redundant revisits, particularly in regions affected by unfavorable dynamics, leading to the highest objective cost. 
Introducing EAFE (middle) alters the coverage pattern by enabling adaptation to environmental dynamics, allowing the policy to avoid high-cost regions and produce smoother trajectories, thereby reducing the objective cost. Enabling both PAR and EAFE (right), the policy exhibits a more structured and environment-aware coverage pattern that effectively balances coverage progress with environment-dependent efficiency, achieving the lowest objective cost. 

Figures~\ref{fig:CL_pattern} and~\ref{fig:pattern_policy}
illustrate the complementary roles of curriculum and policy design:
the former shapes the coverage strategies learned across contexts,
while the latter enables adaptation to local geometry, path history,
and environmental dynamics.


%% file: Sections/Appendix.tex
\setcounter{figure}{0}
\renewcommand{\thefigure}{A\arabic{figure}}
\begin{figure}[ht]
  \includegraphics[width=0.46\textwidth, trim={5 5 5 3}]{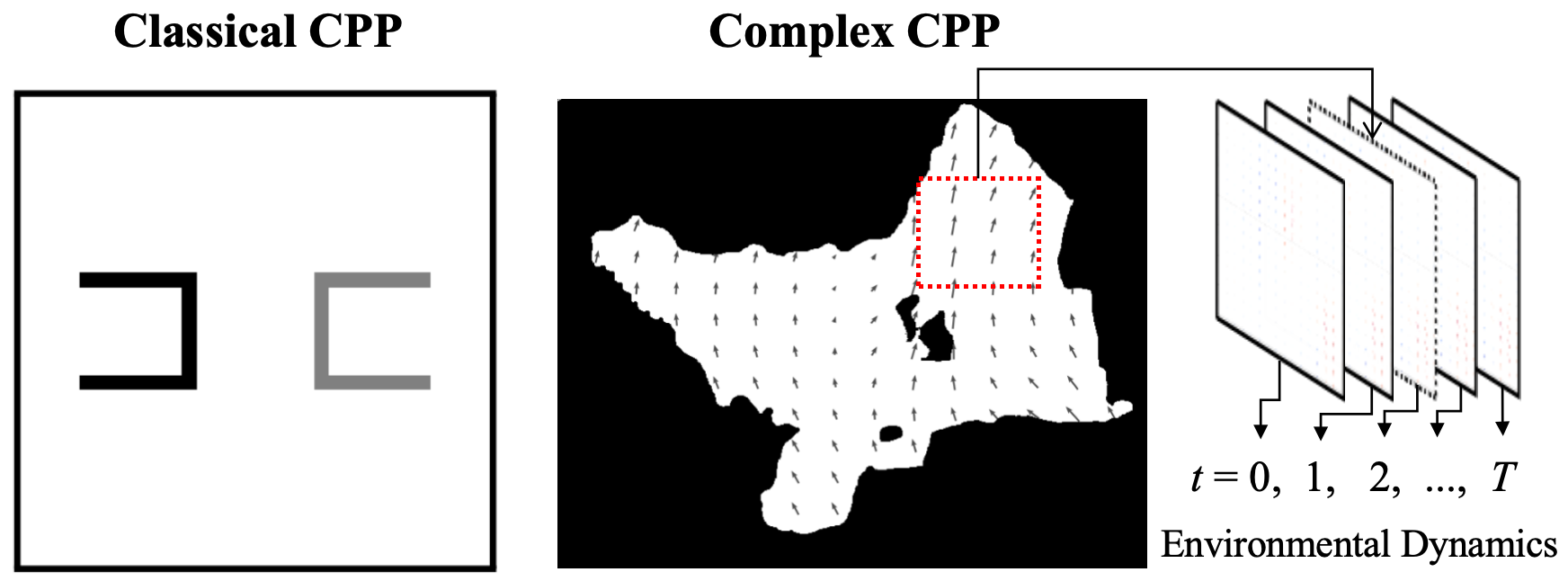}
  \caption{Comparison between CPP and CCPP.}
  \label{fig:ccpp}
\end{figure}

\begin{figure*}[ht]
  \includegraphics[width=0.65\textwidth]{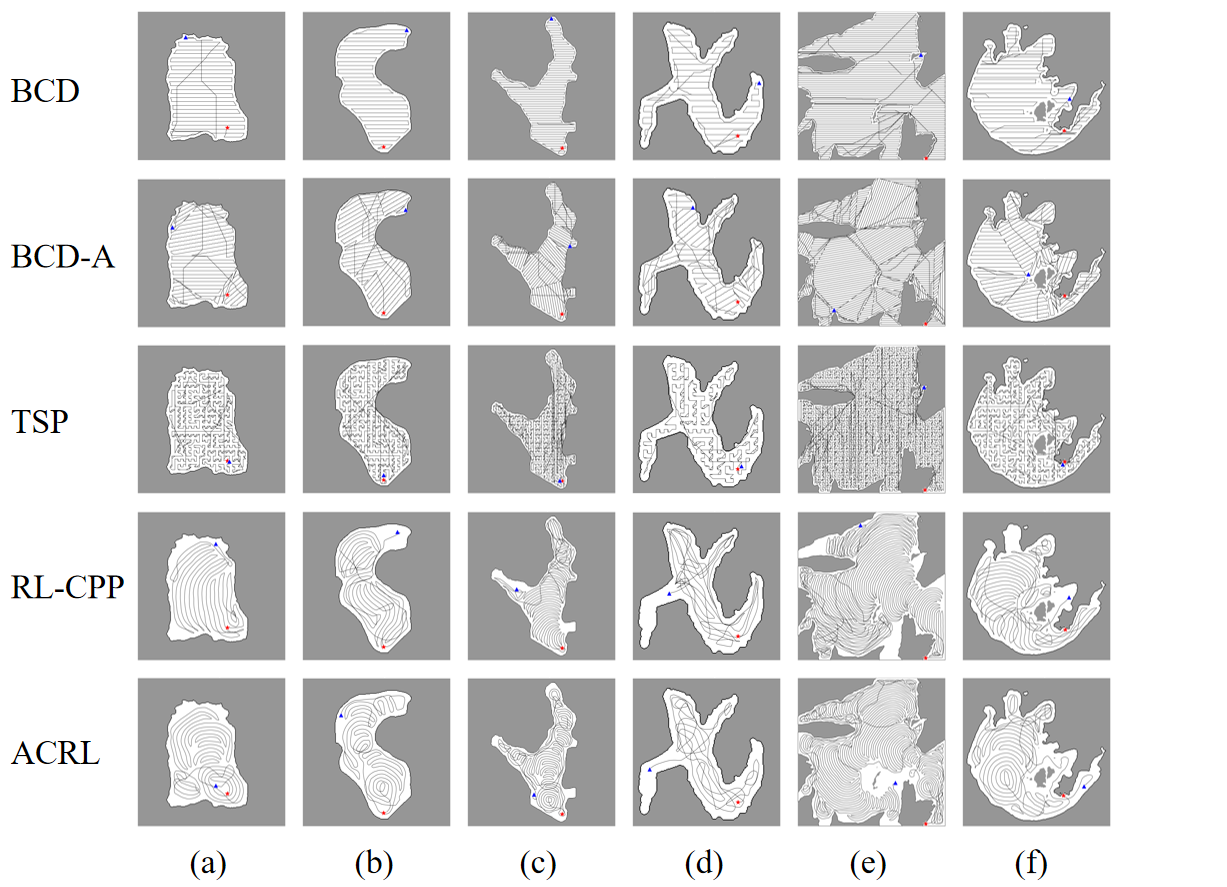}
 \caption{Representative coverage trajectories across the three context regions in Table~\ref{tab:behavior_motivation}. Each region is illustrated by two instances: columns (a)--(b), (c)--(d), and (e)--(f), respectively. Rows compare BCD, BCD-A, TSP, RL-CPP, and ACRL. The red star and blue triangle denote the start and terminal positions.}
  \label{fig:solver-trajectories}
\end{figure*}

\section{Complexity Measures}
\label{sec:TBC_SHC}

\subsection{Topological Branching Complexity (TBC)}
\label{sec:tbc}

In CCPP, workspace geometry often exhibits elongated regions, narrow passages, concavities, and nontrivial topology, which induce long-horizon structural constraints on feasible coverage trajectories and lead to substantial variation in instance-level difficulty.

\begin{figure}[ht]
    \centering
    \includegraphics[width=\columnwidth]{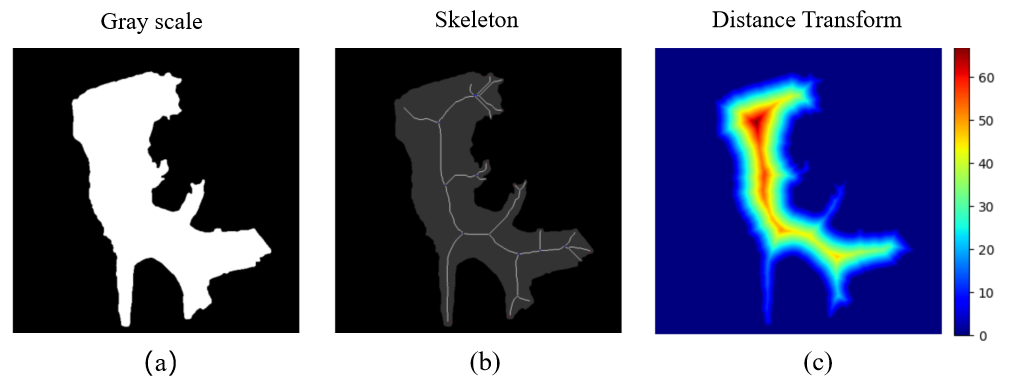}
    \caption{Geometric representations used to construct TBC.
    (a) Binary workspace representation.
    (b) Medial-axis skeleton extracted via thinning, preserving workspace connectivity and branching structure.
    (c) Distance transform, where pixel intensity indicates the distance to the nearest boundary and captures local corridor narrowness.}
    \label{fig:Skeleton}
\end{figure}

The medial-axis skeleton provides a one-dimensional abstraction of the workspace that preserves its connectivity and branching structure, as illustrated in Figure~\ref{fig:Skeleton}. Each skeleton segment $q_i$ corresponds to a corridor-like region and is associated with a segment length $L_i$ and a minimum local width $w_i$. The term $L_i^2/w_i$ jointly characterizes corridor elongation and narrowness, assigning larger contributions to elongated and narrow segments.

Under uniform geometric scaling by a factor $b>0$, both $L_i$ and $w_i$ scale by $b$, while $\mathrm{Area}(\mathcal{W})$ scales by $b^2$. With consistent skeleton segmentation, the area-based normalization in Eq.~\eqref{eq:tbc} removes the overall scale factor up to the numerical stabilizer $\varepsilon_A$. TBC is therefore approximately scale-invariant, characterizing branching and narrow structures rather than workspace size alone.

\subsection{Spatiotemporal Heterogeneity Complexity (SHC)}
\label{sec:shc}

Beyond geometry, traversal cost in CCPP is strongly influenced by environmental dynamics that vary across space and time. We represent these dynamics as a time-varying flow field $\omega=\{\omega_t\}_{t\geq0}$, where $\omega_t:\mathcal{W}\rightarrow\mathbb{R}^2$ specifies the local flow vector at each workspace location and time.

SHC in Eq.~\eqref{eq:shc} aggregates intensity-weighted spatial vorticity over a fixed environmental horizon, independently of the policy trajectory. The positive stabilizer $\epsilon_m$ ensures numerical stability in zero-flow snapshots.

SHC is a task-level descriptor rather than a sufficient statistic of environmental dynamics. Since it averages snapshot-level spatial heterogeneity, it is invariant to permutations of the flow snapshots. Spatially uniform flows have zero vorticity even when their magnitude or direction varies over time, but may still incur substantial traversal costs. These limitations are examined in the extended empirical analysis. During policy execution, EAFE processes current local flow conditions, allowing the policy to respond differently to environmental processes with similar SHC values.

As a concrete instantiation of the traversal-cost model, we consider energy consumption induced by ocean currents, following~\cite{zhao2024energy}. Let $\mathbf{v}_{a,t}$ denote the commanded planar velocity of the agent at step $t$, and let $\omega_t(p_t)$ denote the environmental flow at the agent position $p_t$. The relative velocity with respect to the surrounding flow is
\begin{equation}
\mathbf{v}_{r,t}
=
\mathbf{v}_{a,t}-\omega_t(p_t),
\qquad
V_{r,t}=\|\mathbf{v}_{r,t}\|_2.
\end{equation}

The corresponding power output is modeled as
\begin{equation}
\mathcal{P}(V_{r,t})
=
a_0+a_1V_{r,t}+a_2V_{r,t}^2,
\end{equation}
where $a_0$, $a_1$, and $a_2$ are empirically determined coefficients.

Under the fixed-step simulator, the commanded velocity and local flow are held constant over each decision interval $\Delta t$. The traversal cost over one trajectory segment is defined as
\begin{equation}
e(\tau_{t:t+1};\omega_{t:t+1})
=
\mathcal{P}(V_{r,t})\Delta t.
\label{eq:step_cost}
\end{equation}

The cumulative traversal cost before reaching the target coverage ratio is therefore
\begin{equation}
E(\tau_{0:T_\kappa(\tau)};\omega_{0:T_\kappa(\tau)})
=
\sum_{t=0}^{T_\kappa(\tau)-1}
e(\tau_{t:t+1};\omega_{t:t+1}).
\label{eq:energy_cost}
\end{equation}

Here, $T_\kappa(\tau)$ is the number of decision steps required to reach the target coverage ratio. This formulation captures spatially heterogeneous and time-varying traversal costs induced by environmental dynamics.

\section{Markov Property of the Augmented State}
\label{sec:markov-property}

We justify the Markov property of the augmented state defined in
Section~\ref{sec:cmdp}. For a fixed episode-level context
$c=(\mathcal W_c,\omega^c)$, we assume that the environmental
process evolves according to its current state and time, i.e.,
\begin{equation}
\Pr
\left(
\omega_{t+1}^c
\mid
\omega_{0:t}^c,c
\right)
=
\Pr
\left(
\omega_{t+1}^c
\mid
\omega_t^c,t,c
\right).
\label{eq:environment-markov}
\end{equation}
This condition also covers deterministic dynamics generators, for
which the corresponding conditional distribution is degenerate.
The agent motion at the next step depends only on its current
configuration, the executed action $a_t$, and the current
environmental state $\omega_t^c$.

The remaining history-dependent components of $s_t$ are updated
recursively. After obtaining the next position $p_{t+1}$, the
covered region satisfies
\begin{equation}
\mathcal{U}_{t+1}(\tau)
=
\mathcal{U}_{t}(\tau)
\cup
\left\{
x\in\mathcal{W}_c
\,\middle|\,
\lVert x-p_{t+1}\rVert_2\leq\mu
\right\}.
\label{eq:coverage-state-update}
\end{equation}
Similarly, the path-memory state defined in Section~4.3 satisfies
the recursive update
\begin{equation}
\mathcal{Y}_{t+1}(x)
=
\Gamma\mathcal{Y}_{t}(x)
+
\mathbb{I}
\left[
\lVert x-p_{t+1}\rVert_2\leq\mu
\right].
\label{eq:path-memory-state-update}
\end{equation}
The workspace information $\mathcal W_c$ remains fixed within the
episode, and the time index is updated deterministically from $t$ to
$t+1$. Therefore, conditioned on $c$, the next agent configuration,
environmental state, covered region, path-memory state, and time
index are all determined by the current state $s_t$, the current
action $a_t$, and the one-step transition randomness. Hence,
\begin{equation}
\Pr(s_{t+1}\mid s_{0:t},a_{0:t},c)
=
\Pr(s_{t+1}\mid s_t,a_t,c)
=
\mathcal P_c(s_{t+1}\mid s_t,a_t),
\end{equation}
which establishes the Markov property.

The shaping reward is also Markov with respect to the augmented
state. Specifically, $r_t^{\mathrm{cov}}$ is computed from the
current and next coverage-planning states, while
$r_{c,t}^{\mathrm{eff}}$ depends on the current action $a_t$ and
environmental state $\omega_t^c$. Therefore,
$r_c(s_t,a_t,s_{t+1})$ does not require information beyond the
current transition. 
The Markov property established above applies to the augmented
task state $s_t$, rather than the egocentric observation $o_t$
used by the policy. PAR and EAFE encode multi-scale spatial
information, path history, and local environmental dynamics,
without assuming that $o_t$ is a sufficient Markov state.

\section{Reward Function Design}
\label{sec:reward}

The task-level traversal-cost objective in Eq.~\eqref{eq:ccpp_objective} is distinct from the shaping reward used for SAC training. Following~\cite{jonnarthlearning2025}, we decompose the coverage reward into five terms:
\begin{equation}
\begin{aligned}
r_t^{\mathrm{cov}}
={}&R_{\mathrm{area}}(t)
+R_{\mathrm{TV}}^G(t)
+R_{\mathrm{TV}}^I(t)\\
&+R_{\mathrm{coll}}(t)
+R_{\mathrm{step}}(t).
\end{aligned}
\end{equation}

\noindent\textbf{Newly covered area.}
Let $A_{\mathrm{new}}(t)$ denote the area newly covered at step $t$. We provide a positive reward proportional to this area, normalized by the maximum swept-area scale within one step:
\begin{equation}
R_{\mathrm{area}}(t)
=
\frac{A_{\mathrm{new}}(t)}
{\max(2\mu v_{\max}\Delta t,\epsilon)},
\end{equation}
where $\mu$ is the coverage-footprint radius, $v_{\max}$ is the maximum speed, and $\Delta t$ is the step duration. This term encourages coverage progress and implicitly discourages redundant revisits.

\noindent\textbf{Total-variation regularization.}
Let $C_t$ denote the discretized coverage map of $\mathcal{U}_t(\tau)$ and $V(C_t)$ its discrete total variation, which serves as a proxy for the length of the covered/uncovered boundary. We consider two complementary shaping terms. Global TV penalizes the absolute boundary complexity:
\begin{equation}
R_{\mathrm{TV}}^G(t)
=
-\frac{V(C_t)}
{\max(\sqrt{A_{\mathrm{covered}}(t)},\epsilon)},
\end{equation}
while incremental TV rewards stepwise reductions in boundary complexity:
\begin{equation}
R_{\mathrm{TV}}^I(t)
=
-\frac{V(C_t)-V(C_{t-1})}
{\max(\sqrt{A_{\mathrm{covered}}(t)},\epsilon)}.
\end{equation}

Here, $A_{\mathrm{covered}}(t)$ denotes the accumulated covered area and $\epsilon>0$ ensures numerical stability. The global term encourages compact and hole-free coverage, while the incremental term provides dense feedback for immediate improvements.

\noindent\textbf{Collision penalty.}
To discourage unsafe actions, we penalize collisions with obstacles or workspace boundaries:
\begin{equation}
R_{\mathrm{coll}}(t)
=
-10\mathbb{I}_{\mathrm{coll},t},
\end{equation}
where $\mathbb{I}_{\mathrm{coll},t}$ indicates a collision at step $t$.

\noindent\textbf{Step penalty.}
To encourage efficient completion, a constant penalty is applied at each decision step:
\begin{equation}
R_{\mathrm{step}}(t)=-0.1.
\end{equation}

\noindent\textbf{Environment-efficiency reward.}
In addition to the coverage-oriented terms, we introduce an environment-efficiency reward:
\begin{equation}
r_{c,t}^{\mathrm{eff}}
=
e^{\mathrm{base}}(a_t)-e(a_t,\omega_t^c),
\end{equation}
where $e(a_t,\omega_t^c)$ and $e^{\mathrm{base}}(a_t)$ denote the traversal costs with and without environmental forcing, respectively. A positive reward encourages cost-saving maneuvers, such as exploiting favorable environmental dynamics.

We use $\lambda=3$ to balance coverage progress and traversal efficiency. The resulting discounted shaping return is used for policy optimization, while all solution-quality evaluations use the original traversal-cost objective.

\section{Implementation Details}
\label{app:implementation}
\label{app:instance-generation}

\subsection{Instance Generation and Region Sampling}
\label{sec:instance-generation-details}

Given a target curriculum region $B_n$, we generate each instance by constructing a connected workspace geometry $\mathcal{W}$ and a time-varying environmental dynamics process $\omega=\{\omega_t\}_{t\geq0}$.

\noindent\textbf{Workspace generation.}
We first sample a binary workspace mask from multi-frequency Perlin-noise fields~\cite{perlin1985image}. We enforce the generated workspace to be connected and navigable, and then apply morphological operations, including erosion, dilation, opening, and closing~\cite{haralick1987image}, to refine boundary irregularity, passage width, and branching structure.

These operations allow us to locally narrow or widen passages, smooth or roughen boundaries, and adjust branching patterns while preserving navigability. After each adjustment, TBC is computed from the medial-axis skeleton and local width estimates as described in Appendix~\ref{sec:tbc}. The geometry is accepted once its TBC falls within the target band. Otherwise, the generator parameters are further adjusted or resampled.

\noindent\textbf{Environmental dynamics generation.}
After fixing the workspace geometry $\mathcal{W}$, we generate a time-varying flow process $\omega=\{\omega_t\}_{t\geq0}$ on the workspace grid. The process is produced from spatiotemporal procedural noise with randomized amplitude, spatial frequency, temporal variation, and phase parameters, which jointly control local flow intensity and directional heterogeneity.

These parameters remain fixed within an episode, while the resulting flow field $\omega_t$ evolves over time. SHC is computed over a fixed environmental horizon $H_\omega$, independently of the policy trajectory and coverage stopping time. If SHC falls outside the target band, the flow-process parameters are adjusted or resampled until the target band is reached.

\noindent\textbf{Region assignment and data splits.}
The accepted pair $(\mathcal{W},\omega)$, together with a randomly sampled feasible initial position $p_0$, forms one CCPP instance. Each context is assigned to the two-dimensional complexity region according to
\begin{equation}
\boldsymbol{\xi}(c)
=
\bigl(
\mathrm{TBC}(\mathcal{W}),
\mathrm{SHC}(\omega)
\bigr)
\in B_n.
\end{equation}

For in-distribution instances, candidate geometry and flow-process parameters are sampled from fixed generator priors shared across all data splits. Training instances are generated online from the active curriculum region. Validation and test instances are generated using disjoint random seeds and are never used for policy updates. All variants within each comparison table share the same held-out test set, whereas test sets may differ across tables.

\subsection{Unified ACRL Training Algorithm}
\label{sec:algorithm}

Algorithm~\ref{alg:acrl} summarizes the unified training procedure of ACRL. At each episode, a CCPP instance is generated online from the active curriculum region, and its trajectory is collected using the context-aware policy. The resulting transitions are appended to a single FIFO replay buffer retained across curriculum stages, from which the policy and critics are optimized using the SAC objectives in Eqs.~\eqref{eq:critic} and~\eqref{eq:actor}.

At validation checkpoints, curriculum progression is determined by the progression gate and rollback rule in Eq.~\eqref{eq:task_selecting}. PCA whitening statistics and K-means centers are refreshed only at curriculum transitions and remain fixed within each stage. At each transition, K-means is warm-started from the previous centers and refitted using shared replay and new-region features to maintain cluster-expert correspondence.

\begin{algorithm}[t]
\caption{Unified ACRL Training with SAC}
\label{alg:acrl}
\begin{algorithmic}[1]

\REQUIRE Policy $\pi_\theta$, critics $Q_{\phi_1},Q_{\phi_2}$, ordered regions $\{B_n\}_{n=1}^{N}$, validation interval $E_{\mathrm{val}}$
\ENSURE Trained policy $\pi_\theta$

\STATE Set $n\leftarrow1$, $\mathcal{D}\leftarrow\varnothing$, and $u\leftarrow0$
\STATE Initialize validation statistics $\mathcal{V}$
\STATE Collect warm-up features from $B_1$ and fit $\bar{\mu},P,\{\nu_m\}_{m=1}^{M}$

\FOR{each training episode $e$}
    \STATE Generate a context $c$ with $\boldsymbol{\xi}(c)\in B_n$
    \STATE Reset $\mathcal{M}_c$, observe $o_0$, and set $t\leftarrow0$

    \WHILE{the episode is active}
        \STATE Observe $o_t$ and sample $a_t\sim\pi_\theta(\cdot\mid o_t)$ through PAR, EAFE, and CRAE
        \STATE Execute $a_t$ and obtain $(o_{t+1},r_t)$
        \STATE Append $(o_t,a_t,r_t,o_{t+1})$ to $\mathcal{D}$
        \STATE Sample a mini-batch from $\mathcal{D}$
        \STATE Update $Q_{\phi_1}$, $Q_{\phi_2}$, and $\pi_\theta$ using Eqs.~\eqref{eq:critic} and~\eqref{eq:actor}
        \STATE Update the entropy temperature and target critics
        \STATE $t\leftarrow t+1$, $u\leftarrow u+1$

        \IF{$n<N$ and $u\bmod E_{\mathrm{val}}=0$}
            \STATE Evaluate $\pi_\theta$ on $D_n^{\mathrm{val}}$ and update $\mathcal{V}$
            \STATE Update the stage-best checkpoint $\Theta^\star$

            \IF{$\chi_j=1$}
                \STATE Restore $\Theta\leftarrow\Theta^\star$
            \ELSIF{$G_j=1$}
                \STATE $n\leftarrow n+1$
                \STATE Reset $\mathcal{V}$
                \STATE Refresh $\bar{\mu},P,\{\nu_m\}_{m=1}^{M}$ using replay and new-region features
            \ENDIF

        \ENDIF
    \ENDWHILE
\ENDFOR
\STATE \textbf{return} $\pi_\theta$

\end{algorithmic}
\end{algorithm}

\subsection{Architectures and Hyperparameters}
\label{sec:hyperparameters}

This subsection reports the architectural configurations and major hyperparameters used in our experiments.

\noindent\textbf{MHA-CPP-A baseline.}
To provide an attention-based architectural comparison, we construct MHA-CPP-A following the multi-head attention mechanism of Transformer~\cite{vaswani2017attention}. This baseline replaces the convolution-based feature extractor with stacked multi-head self-attention layers, while retaining the same training protocol and environment-efficiency reward as ACRL. Its architectural configuration is summarized in Table~\ref{tab:attention-details}.

\begin{table}[t]
    \centering
    \caption{Architecture details of MHA-CPP-A.}
    \label{tab:attention-details}
    \begin{tabular}{lc}
        \toprule
        Item & Value \\
        \midrule
        Attention module & Multi-head self-attention \\
        MHA layers & 4 \\
        Embedding dimension & 24 \\
        Attention heads & 4 \\
        Parameters & 424,096 \\
        \bottomrule
    \end{tabular}
\end{table}

\noindent\textbf{Training and ACRL hyperparameters.}
Table~\ref{tab:hyperparameters} summarizes the common SAC configuration and the major curriculum and policy hyperparameters used by ACRL.

\begin{table}[t]
    \centering
    \caption{Common training and ACRL-specific hyperparameters.}
    \label{tab:hyperparameters}
    \begin{tabular}{lc}
        \toprule
        Hyperparameter & Value \\
        \midrule
        \multicolumn{2}{l}{\textit{SAC training}} \\
        Training steps & $8\times10^6$ \\
        Replay buffer size & $5\times10^5$ \\
        Batch size & 256 \\
        Learning rate & $2\times10^{-5}$ \\
        Discount factor $\gamma$ & 0.99 \\
        Reward trade-off $\lambda$ & 3 \\
        \midrule
        \multicolumn{2}{l}{\textit{Curriculum configuration}} \\
        Curriculum stages $N$ & 8 \\
        Progression threshold $\delta$ & 5\% \\
        Validation interval $E_{\mathrm{val}}$ & 20,000 steps \\
        Validation instances & 10 \\
        EMA decay $\beta$ & 0.9 \\
        Plateau patience $k$ & 5 \\
        Stage validation limit $J_{\max}$ & 50 \\
        Rollback threshold $\delta_{\mathrm{rb}}$ & 10\% \\
        \midrule
        \multicolumn{2}{l}{\textit{Policy and CRAE configuration}} \\
        Spatial scales $Z$ & 2 \\
        Scale ratio & 4 \\
        Number of action experts & 4 \\
        Active experts per decision & Top-2 \\
        Path-memory decay $\Gamma$ & 0.95 \\
        \bottomrule
    \end{tabular}
\end{table}

\section{Extended Empirical Analysis}
\label{sec:extend}

\subsection{SHC scope}
\label{sec:complexity-validation}

Table~\ref{tab:boundary_cases} illustrates the scope of SHC.
Because SHC aggregates spatial heterogeneity across snapshots,
strong spatially uniform flows can incur substantial traversal
cost despite having zero SHC. In the rapidly varying
heterogeneous case, the per-snapshot SHC alternates between
0.039 and 0.019. Permuting the same flow snapshots leaves
the aggregated SHC unchanged. These cases clarify that SHC is a task-level spatial
heterogeneity descriptor rather than a sufficient statistic
of traversal difficulty or temporal ordering. Online
adaptation to local flow conditions is instead handled by EAFE.

\begin{table}[t]
\centering
\caption{Boundary cases of SHC. SHC values are reported per
snapshot, and $C_{90}$ is reported as mean $\pm$ std.}
\label{tab:boundary_cases}
\resizebox{\columnwidth}{!}{
\begin{tabular}{lcc}
\toprule
Flow condition & SHC & $C_{90}$ \\
\midrule
Heterogeneous, slow variation
& 0.0043 & $1057.9\pm26.4$ \\
Heterogeneous, rapid variation
& 0.039/0.019 & $1034.7\pm24.2$ \\
Uniform, strong, rapid variation
& 0 & $454216\pm40545$ \\
Snapshot-permuted
& $\{0.031,0.019,0.043\}$ & $623.5\pm47.7$ \\
\bottomrule
\end{tabular}}
\end{table}

\subsection{Curriculum Progression and Retention}
\label{sec:curriculum}

\noindent\textbf{Curriculum progression.}
Table~\ref{tab:stage_transition} reports stage-transition
statistics across 5 independent training seeds.
The variation across stages and seeds reflects the adaptive
allocation of training effort based on validation feedback,
rather than a predetermined curriculum schedule.

\begin{table}[ht]
\centering
\caption{Curriculum stage-transition statistics (mean $\pm$ std.).}
\label{tab:stage_transition}
\begin{tabular}{cc}
\toprule
Stage transition & Steps per stage ($\times10^3$) \\
\midrule
$1\rightarrow2$ & $968\pm20$ \\
$2\rightarrow3$ & $904\pm60$ \\
$3\rightarrow4$ & $524\pm40$ \\
$4\rightarrow5$ & $448\pm30$ \\
$5\rightarrow6$ & $628\pm50$ \\
$6\rightarrow7$ & $680\pm80$ \\
$7\rightarrow8$ & $704\pm50$ \\
\bottomrule
\end{tabular}
\end{table}

\noindent\textbf{Retention.}
Although earlier-stage transitions are gradually overwritten
in the finite FIFO replay buffer, Table~\ref{tab:retention}
shows that $C_{90}$ decreases throughout training across
all three regions. This indicates retention of earlier-stage
capabilities alongside continued improvement on harder tasks.

\begin{table}[t]
\centering
\caption{Checkpoint evaluation ($C_{90}$) on the same
20 held-out instances per context region.}
\label{tab:retention}
\begin{tabular}{lccc}
\toprule
Training steps & T2S2 & T5S5 & T8S8 \\
\midrule
2M & 455 & 587 & 1542 \\
4M & 406 & 540 & 1337 \\
6M & 373 & 519 & 1255 \\
8M & 356 & 507 & 1190 \\
\bottomrule
\end{tabular}
\end{table}

\subsection{Additional Reward Ablations}
\label{sec:further_ablation}

We remove individual reward components while keeping
the curriculum, architecture, and training protocol
unchanged. Each variant is evaluated on the same
20 T2S2 instances over 5 independent 8M-step
training runs. Table~\ref{tab:reward-ablation} shows
that removing any component increases $C_{90}$,
supporting the complementary roles of coverage
shaping and environment-efficiency rewards.

\begin{table}[ht]
\centering
\caption{Reward-component ablation for 90\% coverage.}
\label{tab:reward-ablation}
\begin{tabular}{l|cc}
\toprule
Reward Design & $C_{90}$ & Fail. \\
\midrule
w/o new-coverage reward & 269 & 5\% \\
w/o TV regularization & 248 & 6\% \\
w/o collision penalty & 242 & 5\% \\
w/o step penalty & 245 & 1\% \\
w/o baseline term $e_{base}(a_t)$ in $r_{c,t}^{eff}$ & 252 & 1\% \\
w/o $r_{c,t}^{eff}$ & 257 & 0\% \\
Full reward & 237 & 0\% \\
\bottomrule
\end{tabular}
\end{table}

\subsection{Additional Analysis of CRAE}
\label{sec:CRAE}

\noindent\textbf{Architecture and routing ablations.}
The routing variants compared in the main text isolate the effects of model capacity, expert decomposition, and input-dependent expert selection. The Single MLP uses a single action head without expert decomposition, while the Parameter-matched Single MLP widens this head to approximately match the parameter count of the multi-expert variants. Uniform Expert Aggregation retains four expert branches but replaces cluster-based routing with uniform expert-pair selection and equal aggregation weights.

Increasing the capacity of the single MLP yields only marginal improvements, while uniform expert aggregation performs worse than both single-head variants. These results indicate that the gains of CRAE cannot be attributed merely to increased model capacity or multiple expert branches.

We further compare three routing strategies. The Neural Top-$K$ Gate employs a trainable gating network optimized jointly with the policy. The static router fits PCA and K-means once and remains fixed throughout curriculum training, whereas the stage-wise router is refreshed at curriculum transitions. The static router performs slightly better in the simple region, while stage-wise routing achieves lower costs in the medium- and high-complexity regions. This suggests that adapting the routing structure becomes particularly beneficial as the training distribution diversifies.

\noindent\textbf{Visualization of cluster-based routing.}
To inspect the cluster structure underlying CRAE, we sample fused representations from the replay buffer and apply PCA whitening. The whitening transformation decorrelates feature dimensions and normalizes their scales along the principal directions, providing a balanced feature space for distance-based clustering.

\begin{figure}[ht]
    \centering
    \includegraphics[width=0.85\columnwidth]
    {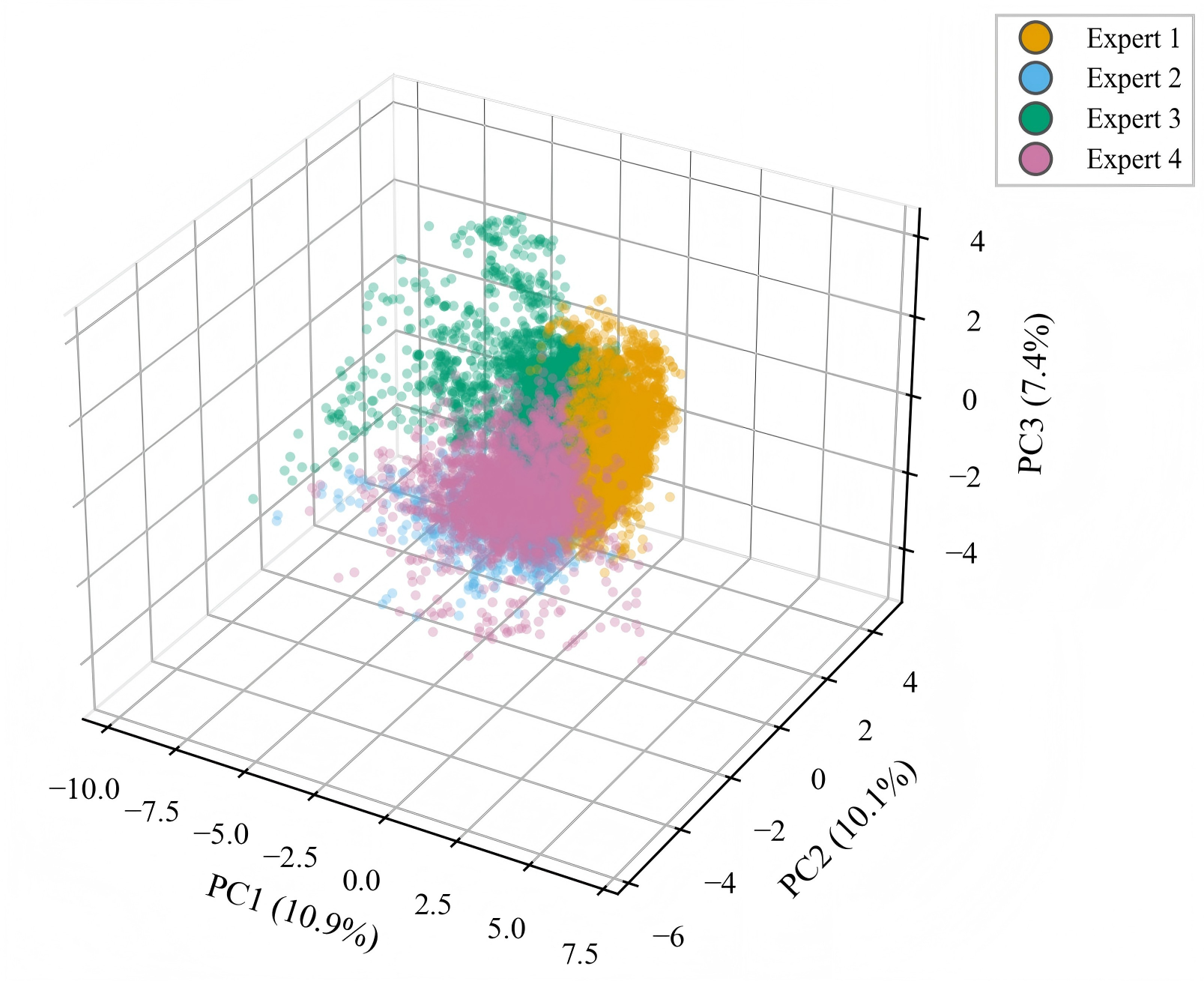}
    \caption{Visualization of the cluster structure underlying CRAE routing.}
    \label{fig:crae_cluster}
\end{figure}

K-means clustering and expert routing are performed in the full whitened feature space. Figure~\ref{fig:crae_cluster} projects the representations onto the first three principal components for visualization. Each point is colored according to its nearest K-means center, resulting in four categories corresponding to the four experts. This nearest-center assignment is used only for visualization, whereas the actual router activates the two nearest experts and aggregates their outputs using distance-based weights.

The four assignments occupy distinguishable but partially overlapping regions in the projected space, suggesting that the fused representations contain meaningful structure for cluster-based expert selection. This visualization provides qualitative support for the routing design rather than evidence of an optimal partition.

\noindent\textbf{Routing stability.}
Despite encoder updates, $87.0\%\pm0.3\%$ of Top-2
assignments remain unchanged within a curriculum stage.
More frequent PCA and K-means refitting (every
250K--1M updates) degrades performance, supporting
curriculum-aligned router updates. 

\begin{figure}[ht]
    \centering
    \includegraphics[width=\columnwidth]
    {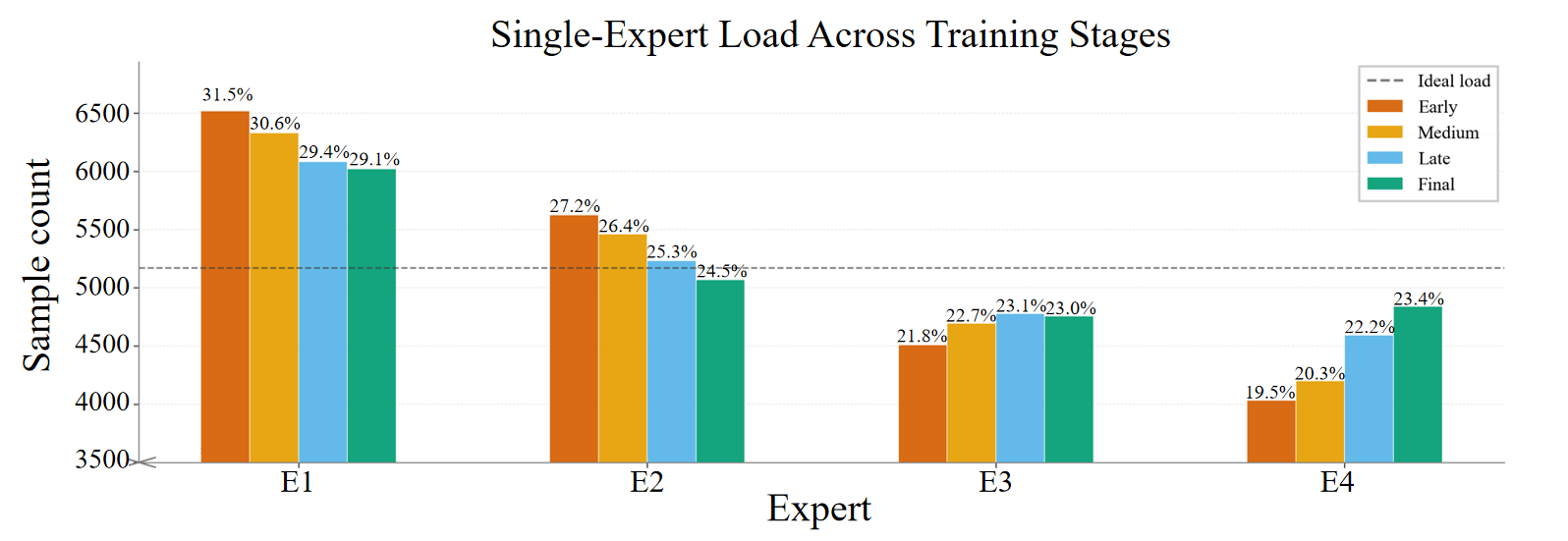}
    \caption{Expert utilization across curriculum stages.}
    \label{fig:expert_load}
\end{figure}

\noindent\textbf{Expert utilization across curriculum stages.}
We further examine whether CRAE suffers from expert collapse during curriculum training. Figure~\ref{fig:expert_load} reports the average share of Top-2 routing assignments received by each expert at the early, medium, late, and final curriculum stages, averaged over sampled state-action transitions.

Expert utilization is relatively skewed at the early stage, when the policy encounters contexts with low TBC and SHC. Nevertheless, all experts receive routing assignments throughout training. As the curriculum progresses toward more diverse and complex contexts, the routing load gradually becomes more balanced. These observations provide empirical evidence against expert collapse and suggest that broader context variation encourages more balanced expert utilization.

\noindent\textbf{Expert specialization.}
We intervene on the trained CRAE policy at inference time by
disabling individual experts or swapping expert pairs, without
retraining. As shown in Table~\ref{tab:expert_interventions},
all interventions increase $C_{90}$, but the magnitude varies
across context regions. For example, disabling $E_1$ increases
the cost by 15.4\% in T2S7 and 41.6\% in T8S8. Swapping
$E_3$ and $E_4$ causes the largest degradation in T7S2.
These context-dependent effects support functional
specialization and the importance of cluster-expert
correspondence.

\begin{table}[ht]
\centering
\caption{Relative changes in $C_{90}$ under inference-time
expert interventions.}
\label{tab:expert_interventions}
\small
\setlength{\tabcolsep}{3pt}
\begin{tabular}{lcccc}
\toprule
Intervention & T2S7 & T7S2 & T8S8 & Avg. \\
\midrule
Disable $E_1$ & +15.4\% & +17.0\% & +41.6\% & +24.7\% \\
Disable $E_2$ & +8.0\% & +16.9\% & +18.0\% & +14.3\% \\
Swap $E_1\leftrightarrow E_2$ & +8.3\% & +12.4\% & +6.5\% & +9.1\% \\
Disable $E_3$ & +8.3\% & +5.9\% & +7.9\% & +7.4\% \\
Disable $E_4$ & +5.9\% & +7.3\% & +22.2\% & +11.8\% \\
Swap $E_3\leftrightarrow E_4$ & +9.9\% & +20.7\% & +6.8\% & +12.5\% \\
\bottomrule
\end{tabular}
\end{table}

\subsection{Adaptation to Local Contexts}
\label{app:dynamics_behavior}

\begin{figure}[ht]
    \centering
    \includegraphics[width=0.8\columnwidth]
    {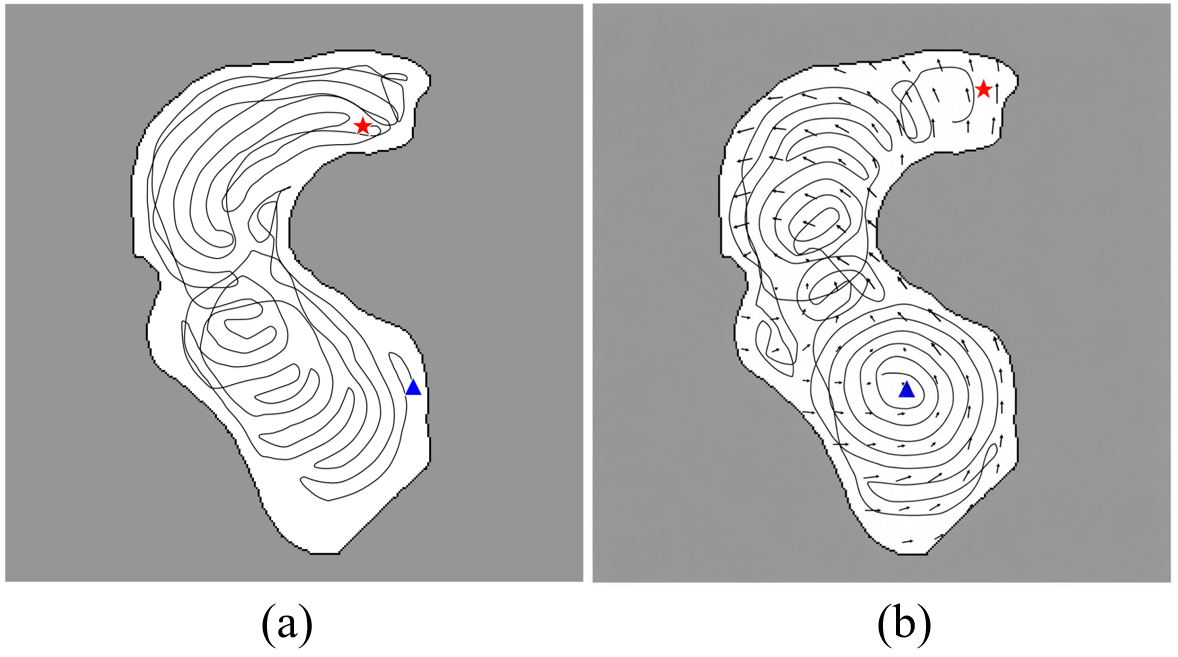}
    \caption{Effect of environmental dynamics on coverage patterns. Left: without environmental dynamics. Right: with environmental dynamics.}
    \label{fig:pattern_dynamics}
\end{figure}

\noindent\textbf{Effect of environmental dynamics.}
Figure~\ref{fig:pattern_dynamics} compares the coverage patterns generated by ACRL on the same workspace at a 90\% coverage target, isolating the effect of environmental dynamics. Without dynamics, traversal cost is primarily determined by path length, and the policy exhibits a more sweeping-like pattern with regularly spaced trajectories.

When spatially varying dynamics are introduced, the policy changes its trajectory organization, incorporating curved and flow-aligned motions to accommodate heterogeneous traversal costs. This example further illustrates that ACRL does not rely on a fixed coverage pattern but adapts its spatial organization and traversal direction to the environmental context.

\noindent\textbf{Adaptation to within-map heterogeneity.}
We compare uniform and composite maps with matched global TBC and SHC. Composite-G combines different local geometric
structures, Composite-D combines different environmental
dynamics, and Composite-GD introduces both types of
heterogeneity. 
As shown in Table~\ref{tab:composite_map}, $C_{90}$ increases
by 4.3\%, 8.4\%, and 13.1\% across the three composite
settings, accompanied by lower worst-region coverage and
more backtracking. Expert switching near region boundaries
increases from 0.275 in uniform maps to 0.352 in
Composite-GD. These results suggest that CRAE responds to
local context variation despite matched global complexity,
although within-map heterogeneity remains challenging.

\begin{table}[ht]
\centering
\caption{Composite-map evaluation with matched global TBC and SHC.
U, G, D, and GD denote uniform, local geometric, dynamic, and joint heterogeneity,
respectively.}
\label{tab:composite_map}
\small
\renewcommand{\arraystretch}{1.2}
\resizebox{\columnwidth}{!}{%
\begin{tabular}{lccccc}
\toprule
Setting & $C_{90}$ &
\shortstack{Worst-region\\coverage} &
Backtracking &
\shortstack{Boundary\\crossings} &
\shortstack{Expert\\switches} \\
\midrule
U &
\shortstack{650.2\\$\pm279.3$} &
\shortstack{0.301\\$\pm0.104$} &
\shortstack{0.327\\$\pm0.233$} &
\shortstack{13.0\\$\pm7.8$} &
\shortstack{0.275\\$\pm0.107$} \\
\addlinespace[3pt]
G &
\shortstack{678.3\\$\pm291.7$} &
\shortstack{0.283\\$\pm0.100$} &
\shortstack{0.351\\$\pm0.245$} &
\shortstack{13.6\\$\pm8.0$} &
\shortstack{0.302\\$\pm0.115$} \\
\addlinespace[3pt]
D &
\shortstack{705.1\\$\pm303.2$} &
\shortstack{0.271\\$\pm0.103$} &
\shortstack{0.370\\$\pm0.255$} &
\shortstack{13.9\\$\pm8.2$} &
\shortstack{0.320\\$\pm0.120$} \\
\addlinespace[3pt]
GD &
\shortstack{735.4\\$\pm316.2$} &
\shortstack{0.255\\$\pm0.105$} &
\shortstack{0.392\\$\pm0.268$} &
\shortstack{14.6\\$\pm8.5$} &
\shortstack{0.352\\$\pm0.126$} \\
\bottomrule
\end{tabular}%
}
\end{table}

\subsection{Performance at 95\% Coverage}
\label{sec:maintable_c95}

Table~\ref{tab:maintable_c95} extends the main comparison to the more stringent 95\% coverage target, following the same evaluation protocol as the $C_{90}$ experiments. We report the mean and standard deviation of $C_{95}$ over five independent runs, together with the failure rates across the same six representative context regions.

ACRL achieves the lowest average $C_{95}$ and failure rate among all compared methods. Compared with RL-CPP-A, ACRL reduces the average traversal cost by approximately 6.3\%. These results complement the 90\% and 99\% coverage evaluations in the main text, demonstrating the effectiveness of ACRL across different coverage requirements.

\begin{table*}[t]
\centering
\caption{Traversal costs and failure rates at 95\% coverage across representative context regions.}
\label{tab:maintable_c95}
\renewcommand{\arraystretch}{0.95}
\resizebox{\textwidth}{!}{
\begin{threeparttable}
\begin{tabular}{lcccccccccccccc}
\toprule
\multirow{2}{*}{Method}
& \multicolumn{2}{c}{[TBC-2, SHC-2]$^\ddagger$}
& \multicolumn{2}{c}{[TBC-2, SHC-7]$^\ddagger$}
& \multicolumn{2}{c}{[TBC-4, SHC-5]$^\ddagger$}
& \multicolumn{2}{c}{[TBC-5, SHC-4]$^\ddagger$}
& \multicolumn{2}{c}{[TBC-7, SHC-2]$^\ddagger$}
& \multicolumn{2}{c}{[TBC-8, SHC-8]$^\ddagger$}
& \multicolumn{2}{c}{Avg. Cost} \\
& $C_{95}$ & Fail.
& $C_{95}$ & Fail.
& $C_{95}$ & Fail.
& $C_{95}$ & Fail.
& $C_{95}$ & Fail.
& $C_{95}$ & Fail.
& $C_{95}$ & Fail. \\
\midrule
BCD \cite{choset1998coverage}
& $339\pm3.7$ & 3\%
& $746\pm10.5$ & 6\%
& $822\pm11.8$ & 8\%
& $1052\pm15.7$ & 10\%
& $1289\pm12.3$ & 12\%
& $1883\pm32.5$ & 25\%
& $1021.8\pm13.9$ & 11\% \\

BCD-A \cite{zhao2024energy}
& $301\pm3.0$ & 3\%
& $707\pm10.2$ & 5\%
& $761\pm11.7$ & 7\%
& $979\pm14.2$ & 10\%
& $1206\pm11.8$ & 12\%
& $1717\pm31.9$ & 22\%
& $945.1\pm12.4$ & 10\% \\

TSP \cite{bormann2018indoor}
& $715\pm7.7$ & 3\%
& $1220\pm16.5$ & 6\%
& $1421\pm19.4$ & 8\%
& $2241\pm30.0$ & 10\%
& $2808\pm25.7$ & 14\%
& $3724\pm63.0$ & 22\%
& $2021.5\pm29.6$ & 10\% \\

\midrule
RL-CPP \cite{jonnarthlearning2025}
& $329\pm3.1$ & \textbf{1\%}
& $653\pm6.6$ & 1\%
& $701\pm8.2$ & 2\%
& $921\pm13.7$ & 3\%
& $1068\pm10.4$ & 4\%
& $1554\pm25.8$ & 8\%
& $871.0\pm13.1$ & 3\% \\

RL-CPP-A
& \textbf{296}$\pm$2.8 & \textbf{1\%}
& $614\pm6.3$ & 2\%
& $662\pm7.7$ & 2\%
& $857\pm12.0$ & 3\%
& $1034\pm11.2$ & 5\%
& $1476\pm25.4$ & 10\%
& $823.1\pm10.4$ & 4\% \\

MHA-CPP-A \cite{vaswani2017attention}
& $350\pm3.2$ & \textbf{1\%}
& $625\pm8.5$ & 3\%
& $671\pm7.5$ & 4\%
& $878\pm11.4$ & 5\%
& $1056\pm10.3$ & 7\%
& $1535\pm25.5$ & 15\%
& $852.5\pm11.2$ & 6\% \\

ACRL
& \textbf{296}$\pm$3.2 & \textbf{1\%}
& \textbf{612}$\pm$7.6 & \textbf{0\%}
& \textbf{643}$\pm$6.8 & \textbf{0\%}
& \textbf{784}$\pm$10.6 & \textbf{1\%}
& \textbf{932}$\pm$10.0 & \textbf{2\%}
& \textbf{1362}$\pm$22.5 & \textbf{5\%}
& \textbf{771.5}$\pm$9.7 & \textbf{2\%} \\
\bottomrule
\end{tabular}
\begin{tablenotes}
\item \textbf{Bold} indicates the best mean cost or failure rate among all methods.
\item[$\ddagger$] TBC-$i$ and SHC-$j$ denote ordered geometry- and dynamics-induced complexity levels corresponding to regions $[i-1,i]\times[j-1,j]$.
\end{tablenotes}
\end{threeparttable}
}
\end{table*}

\subsection{Evaluation on Real Geometries with Model-based Dynamics}
\label{sec:realworld}

\begin{figure*}[ht]
    \centering
    \includegraphics[width=0.75\textwidth]
    {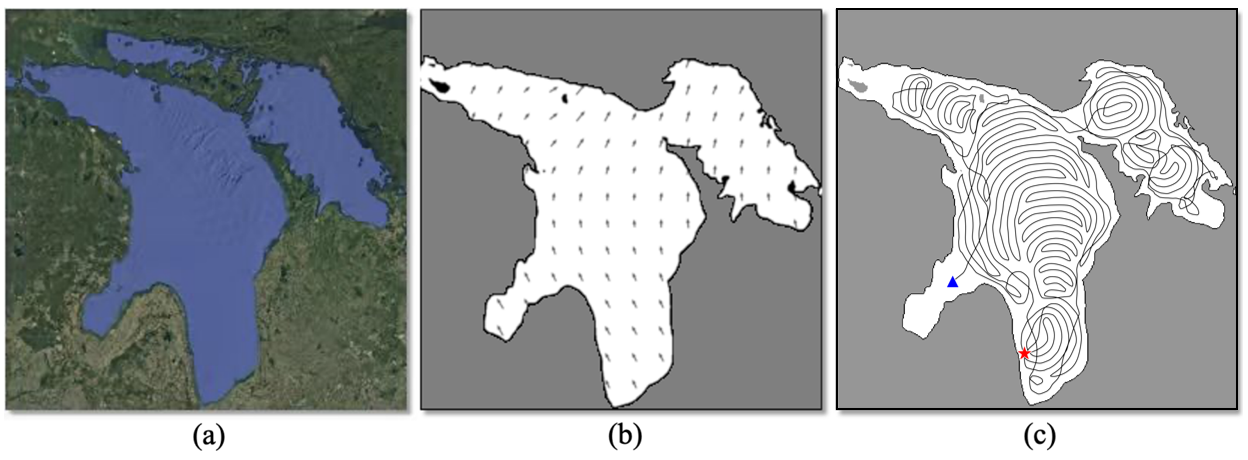}
    \caption{Construction of a CCPP instance from satellite imagery and the resulting coverage trajectory.
    (a) Original satellite map.
    (b) Abstracted CCPP instance with real geometry and simulated environmental dynamics.
    (c) Coverage trajectory generated by ACRL.}
    \label{fig:realmap}
\end{figure*}

\noindent\textbf{Real-world instance construction.}
Figure~\ref{fig:realmap} illustrates the construction of a CCPP instance from satellite imagery. Navigable regions and irregular boundaries, such as shorelines, inlets, and islands, are extracted from the original map. The resulting workspace preserves the real geometry, while spatiotemporally varying environmental dynamics are simulated to emulate wind- or current-induced flows.

Figure~\ref{fig:realmap}(c) presents the coverage trajectory generated by ACRL on the resulting instance, illustrating how the learned policy adapts its coverage behavior to irregular workspace geometry and heterogeneous traversal costs.

\begin{figure*}[ht]
    \centering
    \includegraphics[width=0.9\textwidth]
    {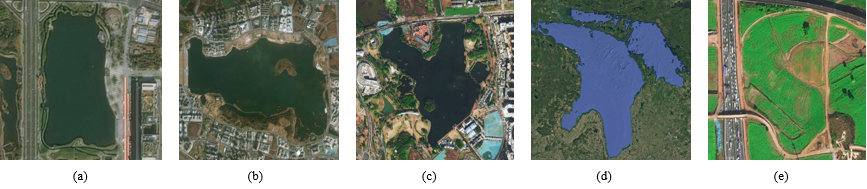}
    \caption{Real workspace geometries extracted from satellite imagery.
    (a)--(d) Lake-surface environments.
    (e) Lawn-mowing environment.}
    \label{fig:realmaps}
\end{figure*}

\noindent\textbf{Comparison results on real workspace geometries.}
Figure~\ref{fig:realmaps} presents five real workspace geometries used for evaluation, including four lake-surface environments and one lawn-mowing environment. These maps exhibit diverse geometric characteristics, including elongated regions, narrow inlets, irregular shorelines, and complex field boundaries.

Table~\ref{tab:realworld} reports the objective costs required to reach 90\% and 95\% coverage. ACRL achieves the lowest traversal cost across all five maps at both coverage targets. Compared with RL-CPP-A, ACRL reduces the average $C_{90}$ from 1011 to 930 and $C_{95}$ from 1093 to 1006.

These results support the generalization of ACRL to realistic workspace geometries under model-based environmental dynamics, complementing the cross-generator and OSCAR evaluations in the main text.

\begin{table*}[t]
\centering
\caption{Traversal costs at 90\% and 95\% coverage on real workspace geometries with model-based environmental dynamics.}
\label{tab:realworld}
\begin{tabular}{lcccccccccccc}
\toprule
\multirow{2}{*}{Method}
& \multicolumn{2}{c}{Map 1}
& \multicolumn{2}{c}{Map 2}
& \multicolumn{2}{c}{Map 3}
& \multicolumn{2}{c}{Map 4}
& \multicolumn{2}{c}{Map 5}
& \multicolumn{2}{c}{Avg. Cost} \\
& $C_{90}$ & $C_{95}$
& $C_{90}$ & $C_{95}$
& $C_{90}$ & $C_{95}$
& $C_{90}$ & $C_{95}$
& $C_{90}$ & $C_{95}$
& $C_{90}$ & $C_{95}$ \\
\midrule
BCD \cite{choset1998coverage}
& 702 & 762
& 1234 & 1309
& 1277 & 1368
& 2055 & 2196
& 1497 & 1631
& 1353 & 1453 \\

BCD-A \cite{zhao2024energy}
& 626 & 680
& 1065 & 1167
& 1131 & 1203
& 1832 & 1973
& 1352 & 1435
& 1201 & 1291 \\

TSP \cite{bormann2018indoor}
& 1365 & 1459
& 2429 & 2624
& 2231 & 2367
& 4005 & 4277
& 2953 & 3207
& 2597 & 2787 \\
\midrule
RL-CPP \cite{jonnarthlearning2025}
& 560 & 606
& 999 & 1068
& 958 & 1038
& 1623 & 1773
& 1307 & 1386
& 1089 & 1174 \\

RL-CPP-A
& 493 & 539
& 963 & 1048
& 949 & 1018
& 1569 & 1673
& 1079 & 1185
& 1011 & 1093 \\

MHA-CPP-A \cite{vaswani2017attention}
& 514 & 569
& 982 & 1050
& 960 & 1031
& 1597 & 1704
& 1147 & 1301
& 1040 & 1131 \\

ACRL
& \textbf{472} & \textbf{514}
& \textbf{852} & \textbf{908}
& \textbf{899} & \textbf{948}
& \textbf{1372} & \textbf{1518}
& \textbf{1054} & \textbf{1142}
& \textbf{930} & \textbf{1006} \\
\bottomrule
\end{tabular}
\end{table*}

\subsection{Inference Time}
\label{sec:inference}

We evaluate the inference time of ACRL and the RL-based baselines on an NVIDIA RTX 4090 GPU with an AMD EPYC 7B13 CPU. The workspace resolutions range from $128\times128$ to $500\times500$, covering both moderate- and large-scale instances.

Table~\ref{tab:inference} reports the average execution time required to reach 90\% coverage, measured over 20 instances at each size. ACRL incurs modest computational overhead relative to RL-CPP and RL-CPP-A due to its additional policy components, while remaining consistently faster than MHA-CPP-A across all evaluated workspace sizes.

These results suggest that the improved coverage performance and behavioral flexibility of ACRL are achieved with moderate additional computational cost.

\begin{table*}[t]
\centering
\caption{Inference time comparison of RL-based methods across different workspace sizes (seconds).}
\label{tab:inference}
\begin{tabular}{lcccccc}
\toprule
Method
& $128\times128$
& $200\times200$
& $300\times300$
& $400\times400$
& $500\times500$
& Avg. Time \\
\midrule
RL-CPP
& 3.63 & 4.97 & 11.97 & 22.88 & 35.19 & 15.72 \\
RL-CPP-A
& 4.11 & 5.30 & 10.28 & 22.72 & 36.83 & 15.84 \\
MHA-CPP-A
& 6.51 & 10.03 & 17.66 & 31.98 & 45.42 & 22.32 \\
ACRL
& 4.34 & 6.92 & 12.35 & 23.59 & 38.16 & 17.07 \\
\bottomrule
\end{tabular}
\end{table*}

\subsection{Curriculum Ablation for Classical CPP}
\label{sec:classical-cl}

To separate the effects of adaptive curriculum progression from those of structured complexity modeling, we additionally evaluate curriculum strategies on classical CPP, where only geometry-induced variation is present.

Table~\ref{tab:classical-cl} reports $C_{90}$ on three representative TBC levels, with 20 independently generated instances at each level. We compare random training without curriculum learning, a naive curriculum with a fixed progression schedule, complexity-agnostic adaptive curriculum learning, and adaptive curriculum learning organized by TBC.

Complexity-agnostic adaptive curriculum learning follows the predefined easy-to-hard stages of Jonnarth et al.~\cite{jonnarthlearning2025} with our adaptive progression rule.

All curriculum variants improve over random training. Adaptive progression further outperforms the fixed curriculum, while explicitly organizing the curriculum by TBC achieves the lowest cost across all three complexity levels. These results complement the curriculum ablations for CCPP in the main text, supporting the complementary effects of adaptive progression and structured task organization.

\begin{table}[t]
\centering
\caption{Ablation study on curriculum learning for classical CPP ($C_{90}$).}
\label{tab:classical-cl}
\begin{tabular}{ccccc}
\toprule
CL & TBC & TBC-2 & TBC-5 & TBC-8 \\
\midrule
$\times$ & $\times$ & 317 & 410 & 510 \\
Naive & $\times$ & 307 & 397 & 498 \\
Adaptive & $\times$ & 280 & 383 & 484 \\
Adaptive & $\checkmark$
& \textbf{260} & \textbf{353} & \textbf{462} \\
\bottomrule
\end{tabular}
\end{table}

\subsection{Additional Cross-generator Results}
\label{sec:additional-cross-generator}

The main cross-generator comparison evaluates ACRL against RL-CPP-A under matched TBC--SHC conditions. Table~\ref{tab:additional-cross-generator} supplements this comparison with results for the original RL-CPP baseline under the same four generator settings.

Together with the results in the main text, these comparisons show that ACRL maintains its performance advantage over both RL-based baselines under individual and simultaneous generator shifts.

\begin{table}[t]
\centering
\caption{Additional RL-CPP results under geometry and environmental dynamics generator shifts.}
\label{tab:additional-cross-generator}
\begin{tabular}{lccc}
\toprule
Geometry & Dynamics & $C_{90}$ & Fail. \\
\midrule
ID & ID & 1464 & 4\% \\
OOD & ID & 1726 & 13\% \\
ID & OOD & 1851 & 8\% \\
OOD & OOD & 2298 & 17\% \\
\bottomrule
\end{tabular}
\end{table}

\section{Discussion on Broader Applicability}
\label{sec:broader_applicability}

Although our empirical evaluation is limited to CCPP, the findings
motivate a broader problem-informed perspective for RL over complex
optimization families. Task variation may affect not only input
distribution, but also learning difficulty and the relative effectiveness
of different solution strategies. A useful principle is therefore to identify task
factors that affect learning or solution structure and represent them
explicitly through a context space. When different factors play distinct
roles, a multi-dimensional representation can preserve distinctions lost
in a scalar difficulty score or implicitly mixed training distribution.
A CMDP provides a natural formalism for connecting these task-level
contexts with sequential decision-making under a unified policy.

The resulting task structure can guide learning at two complementary
levels. Curriculum progression can allocate training effort according to
task relationships and learning progress, while policy adaptation combines
shared learning with selective specialization when contexts favor different
strategies. This perspective is most relevant when task variation can be described by observable or learnable factors and when contexts share decision regularities but retain distinct solution regimes. It is less informative when all instances favor essentially the same strategy, or when tasks are so unrelated that little policy sharing is beneficial.

The relevant task factors may be specified from domain knowledge or identified from data, while the choice of curriculum topology and specialization mechanism remains problem-dependent. Empirical validation on other optimization task families, including the identification of relevant task factors and the design of appropriate curriculum and policy adaptation mechanisms, remains an open research direction.


